\documentclass[10pt,twocolumn,letterpaper]{article}

\usepackage{cvpr} % uncomment this for the final submission
\usepackage{times}
\usepackage{epsfig}
\usepackage{graphicx}
\usepackage{amsmath}
\usepackage{amssymb}
\usepackage{booktabs,tabularx}
\usepackage[sort]{cite}
\usepackage[pagebackref=true,breaklinks=true,letterpaper=true,colorlinks,bookmarks=false]{hyperref}
\usepackage[most]{tcolorbox}
\newtcolorbox{promptbox}[1]{colback=gray!4, colframe=gray!45, boxrule=0.4pt, arc=1.5pt, left=4pt, right=4pt, top=2pt, bottom=2pt, fonttitle=\bfseries\small, coltitle=black, colbacktitle=gray!15, title={#1}, fontupper=\small}

\begin{document}

\title{Face2Doc: Identity-Preserving Conversion of Unconstrained Face Images into Document-Style Portraits}

\author{Raul Ismayilov \quad Dzemila Sero \quad Luuk Spreeuwers \\
University of Twente\\
Enschede, Netherlands \\
{\tt\small \{raul.ismayilov, d.sero, l.j.spreeuwers\}@utwente.nl}
}

\maketitle
\thispagestyle{empty}

\begin{abstract}
Many face biometric systems, from border and immigration inspection to differential morphing attack detection (\mbox{D-MAD}), assume document-style facial images compliant with ISO/IEC 39794-5, which tools such as Open Source Face Image Quality (OFIQ) help assess automatically. Since most in-the-wild photographs are non-compliant, these systems are often developed on small-scale controlled datasets and degrade on unconstrained inputs with variations in pose, expression, or illumination. Rather than adapting these systems to unconstrained data, we present Face2Doc, which converts in-the-wild images into identity-preserving, compliant document-style portraits, a process we term \mbox{\emph{documentization}}. The model is trained progressively on controlled portraits, their synthetic degradations, and real-world images with curated synthetic targets. Compared to the evaluated baselines, which trade identity preservation against OFIQ-assessed quality, our method achieves both, with the highest identity similarity and only marginally increased verification error rates. When applied to D-MAD, documentization can improve detection, particularly for strongly non-compliant live captures.
\end{abstract}

\section{Introduction}
Many operational face biometric systems, such as those used in border and immigration inspection or identity document issuance, require standardized document-style portraits. These portraits are characterized by frontal pose, neutral expression, uniform illumination, and a plain background, as specified in ICAO Doc 9303~\cite{icao9303} and ISO/IEC 39794-5~\cite{iso39794_5}. To support the assessment of facial image quality, ISO/IEC 29794-5~\cite{iso29794_5} defines several quality measures, and the Open Source Face Image Quality (OFIQ) framework~\cite{ofiq, ofiq_repo} provides its reference implementation.

Training and evaluating such systems requires large collections of compliant document-style portraits. However, existing large-scale face datasets~\cite{webface, celebahq, easyportrait} consist mostly of non-compliant in-the-wild photographs. Thus, development often relies on small controlled databases~\cite{frll, chicago_db_1}, as collecting compliant data is limited by privacy, consent, licensing, and cost. To address this, current research generates document-style portraits synthetically~\cite{onot, icao_curriculum, fluxsynid}. Training on such data leaves the domain gap at inference unresolved, as real captures remain predominantly non-compliant. Existing work narrows this gap by adapting the models to the data, either by training on large amounts of synthetic data~\cite{sfdemorpher} or by continually refining the deployed detector with live captures acquired during operation~\cite{online_dmad}.

A third option is to adjust the data to the biometric system instead, turning real, unconstrained face images into the identity-preserving document-style portraits it expects. In this way, models could be trained entirely on synthetic data, with real captures converted into the document-style format at deployment. This would reduce the burden of handling the wide range of image variations in operational scenarios. Such a transformation would also make current large-scale non-compliant datasets usable for training these biometric systems. We refer to this task as \emph{documentization}.

Documentization is difficult for two reasons. First, non-compliant attributes that must be corrected, such as hair over the face or a smiling expression, have been shown to carry identity cues~\cite{blendface}. Thus, correcting them too strongly would change the person, while correcting them too weakly would not resolve the non-compliance. Second, paired training data is lacking, since controlled databases provide compliant portraits without unconstrained counterparts, and unconstrained datasets have no compliant ground truth.

In this work, we present Face2Doc, which builds its own training pairs. Our contributions are
fourfold:
(i) a progressive training scheme that adapts Qwen-Image-Edit~\cite{qie} to document-style portraits
from a controlled database and learns corrections from their synthetic degradations,
guided by an identity loss that keeps outputs faithful to the person in the input;
(ii) a curation pipeline that turns the model's own restorations of real unconstrained portraits
into training targets through automatic SegFace~\cite{segface} and Vision-Language Model (VLM)
checks, targeted editing, and human inspection;
(iii) an evaluation showing that Face2Doc achieves both high OFIQ acceptance and the highest identity
similarity among the evaluated methods, and that documentization can benefit Differential Morphing
Attack Detection (D-MAD)~\cite{magic_passport, MAD}; and
(iv) a public release of the code and models\footnote{\url{https://github.com/Raul2718/Face2Doc}}.

\section{Related Work}
\par{\textbf{Face normalization.}} Normalizing face images has mostly been addressed one attribute at a time. Head pose has been corrected with 3D reference models~\cite{frontalization_3d,7298679} and, more recently, with single-image frontal view synthesis using generative models~\cite{8237529,10658343}. Dedicated generative models have been shown to correct illumination~\cite{10376629,10.1145/3687903}, remove eyewear~\cite{9878847,Li_2026_CVPR} and makeup~\cite{11147751,Gavas_2026_CVPR}, and neutralize expressions~\cite{9407808}. Fewer works normalize several attributes at once~\cite{7298679,8099844,8954431}, typically at low resolution and with limited realism. StyleFNM~\cite{stylefnm}, which is closest to our task, uses StyleGAN2~\cite{stylegan2} to map faces to a passport-like format by removing sunglasses and correcting pose, illumination, expression, blur, and background. However, it operates at low resolution ($128\times128$), has no public implementation, and is evaluated only by face recognition accuracy, not by face image quality measures such as OFIQ.

\par{\textbf{Diffusion-based editing and identity preservation.}} 
Recent instruction-based image editing models can perform a range of corrections from a single text prompt. However, they often fail to preserve biometric identity information~\cite{editedid}, as generative facial editing in general degrades face recognition~\cite{10744430}. For this reason, identity-conditioned image generation methods are designed to inject the desired identity into the diffusion process through additional conditioning modules~\cite{pulid,infiniteyou} or features extracted by face recognition models~\cite{arc2face}. While these methods tend to retain identity better, this often comes at the cost of controllability~\cite{infiniteyou}. Lastly, although blind face restoration methods~\cite{codeformer,LU2025111312} have been shown to preserve identity while improving image quality, they preserve non-compliant attributes such as pose and expression by design.

\par{\textbf{Synthetic document-style portraits.}} While unconstrained synthetic face datasets~\cite{sface,dcface} ease privacy and collection constraints, they are of limited use for tasks built around document-style images. These include generating and detecting morphing attacks~\cite{magic_passport,MAD}, assessing ICAO compliance~\cite{icao_biolab,biogaze}, and verifying live captures against passport references. Several works target synthetic document-style imagery. ONOT~\cite{onot} generates ICAO-compliant mugshots, FLUXSynID~\cite{fluxsynid} generates paired document-style and live images, and Mudgalgundurao~\etal~\cite{icao_curriculum} use a compliance scoring network to steer diffusion training. Unlike these methods, which generate new synthetic identities, Face2Doc converts real captures of existing individuals into document-style portraits for systems that expect them.

\section{Methodology}
\begin{figure*}[htbp]
\centering
\includegraphics[width=0.98\linewidth]{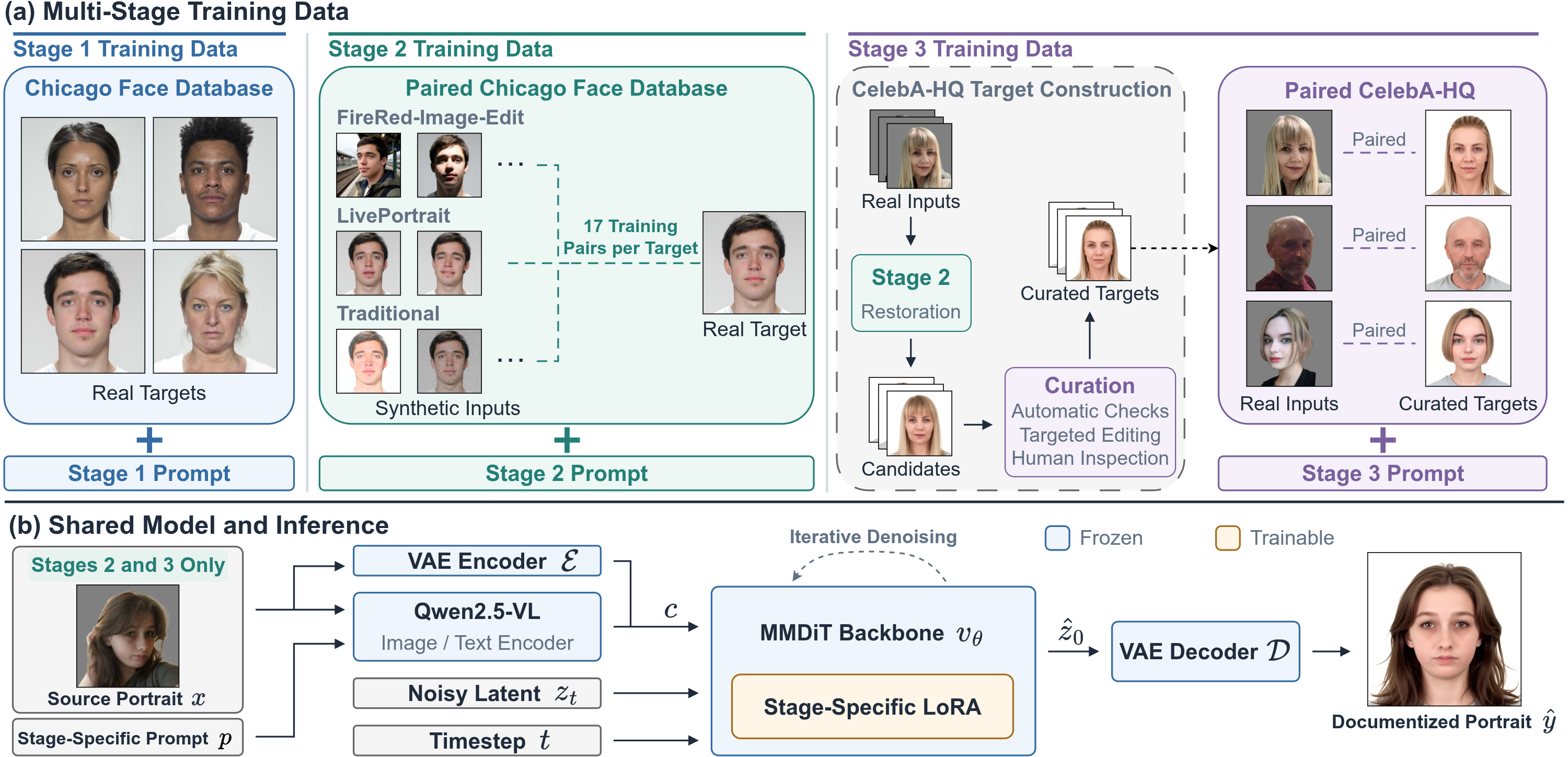}
\caption{Overview of Face2Doc. (a) Training data: Stage~1 adapts the model to the document domain using real CFD portraits, Stage~2 learns documentization from 17 synthetic input variations paired with each CFD target, and Stage~3 extends it to real-world CelebA-HQ inputs paired with curated synthetic targets, constructed from Stage~2 restorations. Stages~2 and~3 are both initialized from Stage~1. (b) Shared architecture: the source latent and Qwen2.5-VL features of the portrait and prompt condition the MMDiT with a stage-specific LoRA. Due to license restrictions, portraits from FRLL~\cite{frll} and EasyPortrait~\cite{easyportrait} are shown in place of the CFD and CelebA-HQ images.}
\label{fig:pipeline}
\end{figure*}

Face2Doc builds on Qwen-Image-Edit-2511 (QIE)~\cite{qie} through three training stages as shown in Fig.~\ref{fig:pipeline}(a). Stages~1 and~2 use the Chicago Face Database (CFD)~\cite{chicago_db_1, chicago_db_2, chicago_db_3}, which provides controlled target portraits close to the desired document-style appearance. We keep one portrait per identity and exclude those with visible teeth or headwear, leaving 792 of 827 identities. Stage~1 uses them to first adapt the model to the document domain. Next, Stage~2 pairs them with synthetic inputs to learn corrections for image quality, pose, expression, and appearance. Finally, in Stage~3, the model is trained with unconstrained CelebA-HQ portraits~\cite{celebahq} as inputs and curated Stage~2 restorations as document-style targets.

Figure~\ref{fig:pipeline}(b) illustrates the shared architecture for text- and image-conditioned inference. The source portrait $x$ passes through two frozen encoders whose outputs form the conditioning $c$ for the Multimodal Diffusion Transformer (MMDiT)~\cite{mmdit}. The Variational Autoencoder (VAE)~\cite{vae} encodes $x$ into the latent $\mathcal{E}(x)$, and Qwen2.5-VL~\cite{qwen25vl} embeds $x$ with a stage-specific text prompt $p$ into multimodal features. Stage~1 conditions on text only, while Stages~2 and~3 also use the source image. Given $c$, the MMDiT predicts the velocity $v_\theta(z_t,t,c)$, where $z_t$ is the current generated latent, $t$ is the normalized timestep, and $\theta$ denotes the trainable adapter parameters. Starting from Gaussian noise $z_1\sim\mathcal{N}(0,I)$, the sampler iteratively updates $z_t$ with the predicted velocities, and the frozen VAE decoder $\mathcal{D}$ maps the final latent $\hat{z}_0$ to the documentized portrait $\hat{y}=\mathcal{D}(\hat{z}_0)$.

\subsection{Stage 1: Domain Adaptation}
Inspired by FLUXSynID~\cite{fluxsynid}, Stage~1 adapts QIE to the CFD portrait domain by training Low-Rank Adaptation (LoRA)~\cite{lora} weights $\theta$, which then initialize Stages~2 and~3. Its conditioning $c$ is the embedding of a fixed prompt $p$ describing the document-portrait appearance.

During training, the frozen VAE encodes each target CFD portrait $y$ into its clean latent \mbox{$z_0=\mathcal{E}(y)$}. We linearly interpolate it with Gaussian noise \mbox{$\epsilon\sim\mathcal{N}(0,I)$} at a timestep \mbox{$t\in(0,1]$}, giving \mbox{$z_t=(1-t)z_0+t\epsilon$}, and train $v_\theta(z_t,t,c)$ to predict the velocity $\epsilon-z_0$ with a timestep-weighted flow-matching objective~\cite{flow_matching, rectified_flow}:
\begin{equation}
    \mathcal{L}_{\mathrm{FM}}
    =
    \mathbb{E}_{y,\epsilon,t}
    \left[
        \frac{w(t)}{N}
        \left\|
            v_\theta(z_t,t,c)-(\epsilon-z_0)
        \right\|_2^2
    \right],
    \label{eq:flow_matching}
\end{equation}
where $w(t)$ is a fixed, empirically derived timestep weighting~\cite{AI_toolkit}, and $N$ is the number of elements in $z_0$.

\subsection{Stage 2: Learning from Synthetic Degradations} \label{sec:stage2}
For each CFD target portrait, we generate 17 synthetic inputs. Ten are traditional degradations, seven adapted from ImageNet-C~\cite{imagenet_c} (defocus blur, motion blur, reduced contrast, brightening, pixelation, shot noise, and JPEG compression) and three additional ones (darkening, dynamic range changes, and grayscale conversion). Two are facial animations with LivePortrait~\cite{liveportrait}, one with large random changes in pose, gaze, and expression, and one with subtle eye and mouth changes that imitate minor inconsistencies. The remaining five use fixed-prompt FireRed-Image-Edit (FIE)~\cite{fie} to add eyewear, headwear, lighting changes, occlusions, and new environments.

\begin{figure*}[htbp]
\centering
\includegraphics[width=0.97\linewidth]{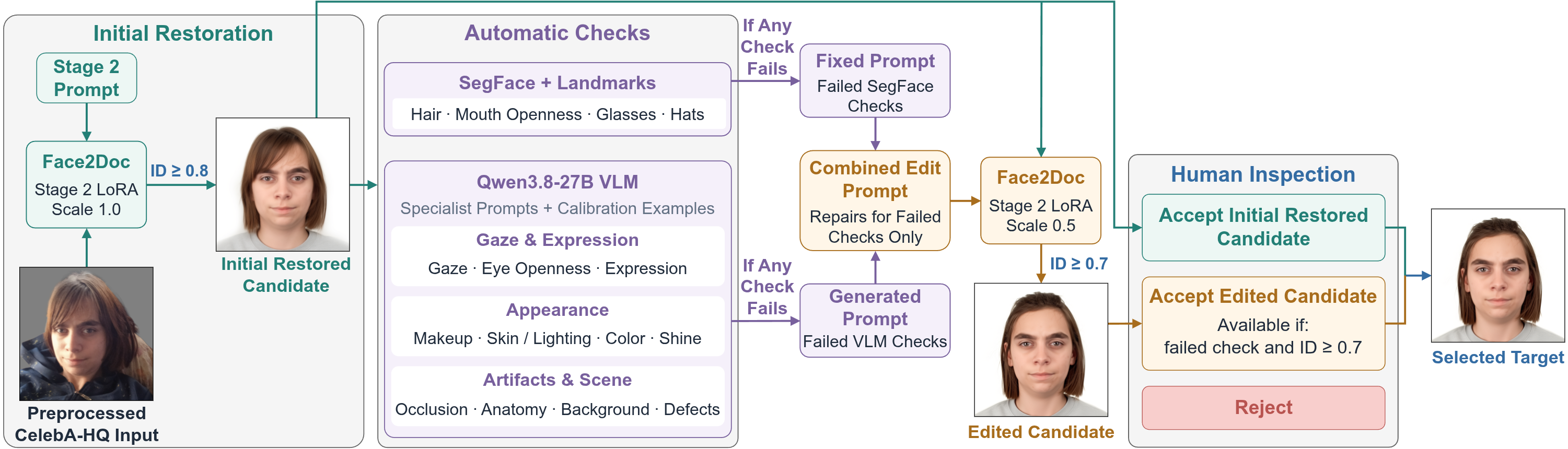}
\caption{Stage~3 target curation. Stage~2 restorations that pass an identity gate are checked for compliance by SegFace and three VLM specialists. Failed checks trigger a second, targeted edit, and human inspection selects the final target from the initial and any edited restoration or rejects the sample. Due to license restrictions, an EasyPortrait~\cite{easyportrait} portrait is shown in place of the CelebA-HQ image.}
\label{fig:vlm_judge}
\end{figure*}

Stage~2 applies Eq.~\eqref{eq:flow_matching} to pairs of a synthetic source portrait $x$ and its real CFD target $y$. Unlike in Stage~1, the conditioning $c$ is formed from $x$ and a restoration prompt $p$ that specifies the desired changes rather than describing the target appearance. Since LivePortrait and FIE inputs involve more complex changes in appearance and facial geometry, we sample each of their variation types three times as often as each traditional degradation type.

\par{\textbf{Identity loss.}} To encourage identity preservation, we supplement flow matching with an identity loss on the one-step estimate of the clean portrait, \mbox{$\hat{y}_t=\mathcal{D}(z_t-t\,v_\theta)$}. Identity similarity is measured with a frozen AdaFace~\cite{adaface} Face Recognition System (FRS), after MTCNN~\cite{mtcnn} alignment.

\par{\textbf{Identity reference.}} The identity loss compares the estimated portrait $\hat{y}_t$ with an identity reference $r$, the portrait whose identity should be preserved. For traditional degradations, we set $r=y$, the clean CFD target, as pixel-level degradations do not alter identity. In contrast, generative editing can alter identity~\cite{10744430}, leaving $y$ a poor identity match for the input. For LivePortrait and FIE inputs, we therefore set $r=x$, the synthetic source portrait. Flow matching still guides the output toward the document-style appearance of $y$, while the identity loss preserves the identity shown in $x$. With $S$ as the cosine similarity of aligned AdaFace embeddings, the per-example identity loss is
\begin{equation}
    \ell_{\mathrm{ID}} = 1-S(\hat{y}_t,r).
    \label{eq:identity_loss}
\end{equation}

\par{\textbf{Timestep weighting.}} As the one-step estimate is unreliable at high noise, we weight the identity loss by
\begin{equation}
\lambda_k(t) = \eta_k\, g_k(t)\, \mathbf{1}[t < 0.9],
\label{eq:id_weight}
\end{equation}
where $k \in \{\mathrm{S2}, \mathrm{S3}\}$ denotes the training stage, $\eta_k$ controls the identity-loss strength, the indicator function $\mathbf{1}[t < 0.9]$ equals 1 for $t < 0.9$ and 0 otherwise, disabling identity supervision at the highest noise levels, following FIE~\cite{fie}, and $g_k(t)$ sets which timesteps the loss emphasizes. Motivated by ReF-LDM~\cite{refldm}, Stage~2 uses $g_{\mathrm{S2}}(t) = 1 - t$, focusing identity supervision on low-noise estimates. With $\eta_{\mathrm{S2}} = 0.15$, the complete Stage~2 objective is
\begin{equation}
    \mathcal{L}_{\mathrm{S2}}
    =
    \mathcal{L}_{\mathrm{FM}}
    +
    \mathbb{E}_{(x,y),\epsilon,t}
    \left[
        \lambda_{\mathrm{S2}}(t)\,\ell_{\mathrm{ID}}
    \right].
    \label{eq:stage2_objective}
\end{equation}

\subsection{Target Curation for Stage~3} \label{sec:vlm_judge}
The synthetic CFD variations of Sec.~\ref{sec:stage2} cannot cover all corrections that unconstrained inputs require, such as clearing hair from the face or removing excessive makeup. To cover these, we use CelebA-HQ~\cite{celebahq} as a source of unconstrained portraits with diverse poses, expressions, lighting, and occlusions. However, these images lack paired document-style targets. Thus, we approximate them with restorations from the trained Stage~2 model, refined through targeted editing and human inspection, as shown in Fig.~\ref{fig:vlm_judge}.

We organize CelebA-HQ by identity, allocate 80\% of identities to target construction (4,974 identities, 24,872 images), and hold out the rest for validation. Initial restorations are generated with a frozen Stage~2 at LoRA scale 1.0, which applies the learned weight update at full strength. To limit identity drift, candidates are retained when their AdaFace cosine similarity to the input is at least 0.8.

Each retained restoration is then checked by SegFace~\cite{segface} for hair covering the face region enclosed by the facial landmarks, a visible inner mouth, and glasses or headwear. In parallel, Qwen3.8-27B~\cite{qwen38} uses three specialist prompts to evaluate gaze, eye openness, and expression; makeup, color, illumination, and facial shine; and occlusions, rendering artifacts, background, and other image defects. Each specialist reports on every criterion separately and proposes repairs only for identified defects.

When any check fails, predefined prompts for SegFace findings are combined with the VLM-generated repair prompts, which replace the general Stage~2 prompt in a second editing pass. We reduce the Stage~2 LoRA scale to 0.5 to permit changes beyond its learned restoration behavior. Edited candidates must retain an AdaFace similarity of at least 0.7 to the input, allowing some identity variation in exchange for improved document-portrait compliance.

Since automatic assessments, including OFIQ, are error-prone and incorrect targets would mislead training, the final targets are set by a human inspector (one of the authors). For each input passing the initial identity gate, the inspector verifies its initial and, if available, edited restoration against the same criteria as the SegFace and VLM checks and accepts one that meets them or rejects the sample.

Of the 24,872 inputs, 4,801 fail the initial identity gate. The automatic checks flag 12,878 candidates for editing, of which 535 edited results fail the second identity gate. Human inspection accepts 5,152 initial restorations and 4,319 edited candidates, rejecting the rest, as no available restoration meets the criteria. The final dataset contains 9,471 pairs across 3,502 identities, 45.6\% of them with edited targets.

\subsection{Stage 3: Real-World Data with Curated Targets}
To cover broader real-world variations, Stage~3, initialized from the Stage~1 LoRA, trains on the curated CelebA-HQ pairs, with identities sampled uniformly. The restoration prompt $p$ is expanded to request additional makeup removal and clearing hair from the face.

\begin{figure*}[htbp]
\centering
\includegraphics[width=0.96\linewidth]{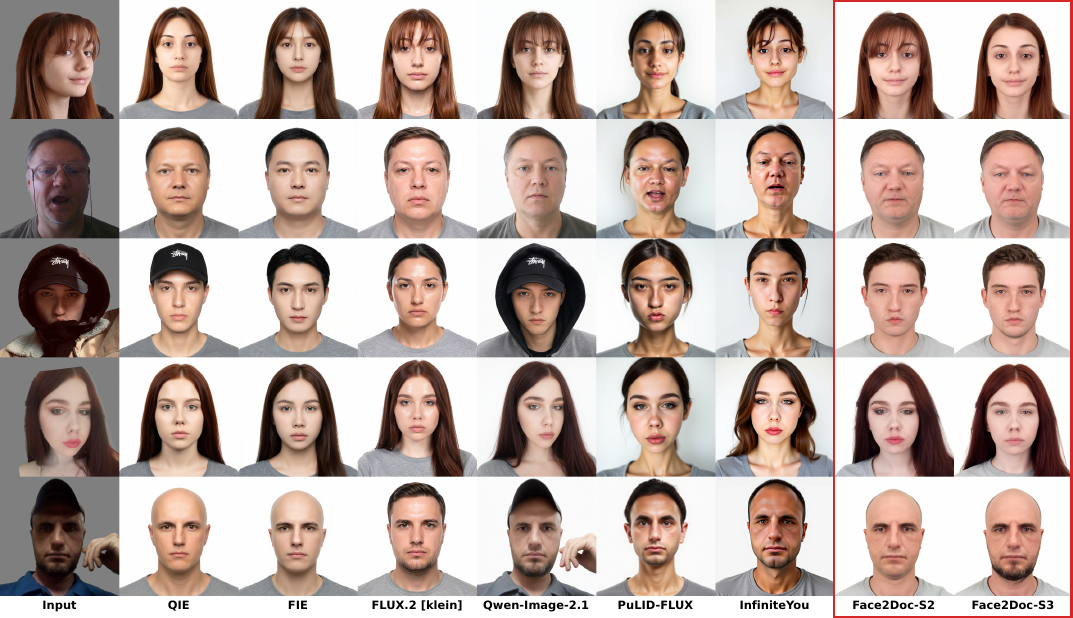}
\caption{Qualitative comparison of Face2Doc with competing methods on EasyPortrait samples. Each row shows an unconstrained input (left) and the corresponding documentized outputs. The final two columns show Face2Doc-S2 and Face2Doc-S3.}
\label{fig:qualitative-comparison}
\end{figure*}

Stage~3 sets $r=y$ (the curated synthetic target) in Eq.~\eqref{eq:identity_loss}. We observed that identity supervision against the real input $x$ encouraged the retention of makeup, hair occlusions, and non-neutral expressions that documentization should remove (Tab.~\ref{tab:ablation}), consistent with identity-attribute entanglement~\cite{blendface}. This choice aligns identity supervision with the desired attribute corrections but inherits any identity inaccuracies of the curated synthetic targets.

The broader appearance changes required in Stage~3 motivate identity guidance during the formation of coarse facial structure. Inspired by FIE~\cite{fie}, Stage~3 uses $g_{\mathrm{S3}}(t) = t$ in Eq.~\eqref{eq:id_weight}, shifting emphasis toward higher-noise timesteps, while the cutoff at $t = 0.9$ still excludes the least reliable estimates. With $\eta_{\mathrm{S3}} = 0.05$, $\mathcal{L}_{\mathrm{S3}}$ follows Eq.~\eqref{eq:stage2_objective} with $\lambda_{\mathrm{S3}}$.

\section{Experiments}
\par{\textbf{Implementation Details.}} All three stages train rank-32 LoRAs while QIE stays frozen. For faster inference, we use the Lightning LoRA~\cite{lightning_lora} with four denoising steps. This reduces the time per $1024 \times 1024$ image on an NVIDIA RTX PRO 6000 GPU from 50.9\,s for QIE to 3.4\,s. Further hyperparameters are given in the supplementary material.

\par{\textbf{Evaluation Setup.}} We compare Stage~2 (Face2Doc-S2) and Stage~3 (Face2Doc-S3) with four image editing models, QIE~\cite{qie}, FIE~\cite{fie}, Qwen-Image-2.1~\cite{qwenimage21}, and FLUX.2 [klein]~\cite{flux2klein}, and two identity-conditioned generators, PuLID-FLUX~\cite{pulid,pulid_github} and InfiniteYou~\cite{infiniteyou}. All methods receive the same source portraits after alignment to the median CFD head placement and background removal using BiRefNet~\cite{birefnet}. We use the same preprocessing for CelebA-HQ target construction in Sec.~\ref{sec:vlm_judge}. Both Face2Doc stages and the image editing models use the Stage~3 restoration prompt, while PuLID-FLUX and InfiniteYou use the portraits as identity references and receive a descriptive version of the prompt. Both specify a frontal pose, direct gaze, neutral expression, even lighting, a white background, and a face free of makeup, occluding hair, and accessories.

The evaluation datasets contain one randomly selected image per identity: 1{,}570 from the EasyPortrait test split~\cite{easyportrait}, 1{,}711 from LFW-Test~\cite{lfw}, and 568 uncontrolled photographs from FRGC~\cite{frgc}.

\subsection{Qualitative Results}
Figure~\ref{fig:qualitative-comparison} shows five EasyPortrait examples with head rotation, poor lighting, occlusions, headwear, and makeup.

\begin{figure*}[htbp]
\centering
\includegraphics[width=0.97\linewidth]{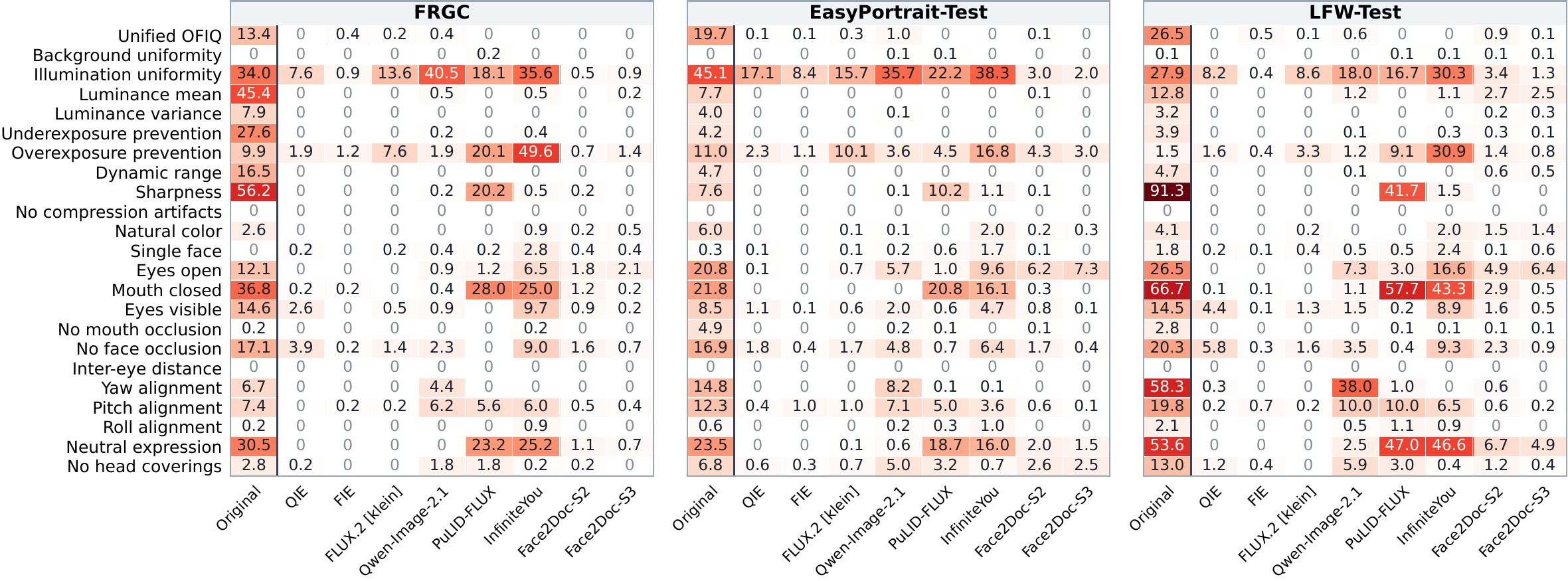}
\caption{OFIQ discard rates (\%) across three datasets at the 5\% UC1 thresholds of draft ISO/IEC TR 25722. Lighter cells indicate fewer discards. Colors are power-scaled with exponent 0.75.}
\label{fig:ofiq_components}
\end{figure*}

QIE, FIE, and FLUX.2 [klein] produce frontal portraits with plain backgrounds but can alter distinctive facial features. PuLID-FLUX and InfiniteYou retain more resemblance but can produce stylized faces, uneven lighting, or non-neutral expressions. Qwen-Image-2.1 preserves facial appearance more closely but retains hair over the face in row~1, head rotation in row~4, and headwear in rows~3 and~5.

In contrast, both Face2Doc stages documentize the portraits while retaining a close resemblance to the inputs. Face2Doc-S2 retains occluding hair in row~1 and makeup in row~4, two corrections outside its training scope, and removes the beard in row~5. Face2Doc-S3 clears the hair, reduces visible makeup, and preserves the beard while removing the cap and hand. It also produces slightly more neutral expressions in rows~2--4.

\subsection{Identity Preservation and OFIQ Acceptance}
We assess document-style quality using OFIQ~\cite{ofiq, ofiq_repo}, the reference implementation of the ISO/IEC 29794-5~\cite{iso29794_5} face image quality measures. Figure~\ref{fig:ofiq_components} reports the discard rate of each of the 23 measures for which the working draft of ISO/IEC TR 25722~\cite{iso25722_draft,iso25722_draft_thresholds} specifies thresholds. We use the thresholds for use case UC1 (capture of reference images for identity documents), which the draft provides for several target discard rates on operational UC1 images. We select those that discard 5\% of these images per measure. Since compliant operational images are thus discarded by design, some discards may be false rejections by OFIQ rather than true non-compliances. As the thresholds are not yet final, absolute discard rates may change, although all methods are compared under the same thresholds.

The original images show high discard rates on many measures, and their low discard rate for background uniformity stems from the shared BiRefNet preprocessing, not the source data. PuLID-FLUX and InfiniteYou retain noticeably higher discard rates, particularly for mouth closure and expression neutrality, consistent with the qualitative observations. Qwen-Image-2.1 improves on them but, by reproducing the input's appearance closely, also retains its non-compliances. QIE, FIE, FLUX.2 [klein], and Face2Doc achieve low discard rates on most measures across all three datasets. Compared with Face2Doc-S2, Face2Doc-S3 further reduces discard rates for face occlusion, mouth closure, and expression neutrality, for which its curated data adds real-world examples. On LFW-Test, they drop from 2.3\% to 0.9\%, 2.9\% to 0.5\%, and 6.7\% to 4.9\%. For Face2Doc-S3, the highest remaining rates concern eye openness, although visual inspection confirms open eyes and most discarded images score marginally below the decision threshold.

\begin{figure}[htpb]
\centering
\includegraphics[width=\linewidth]{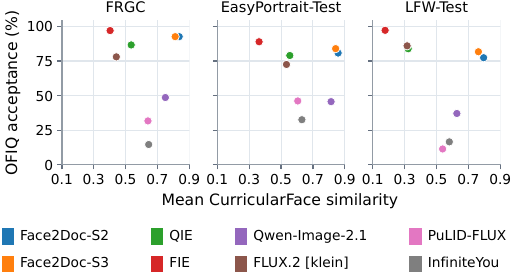}
\caption{Identity similarity versus OFIQ acceptance (percentage passing all 23 measures) at the 5\% UC1 thresholds. Methods closer to the top-right corner produce more compliant portraits while better preserving identity.}
\label{fig:identity_ofiq}
\end{figure}

Low discard rates, however, do not establish that the portraits represent the same person. Thus, Fig.~\ref{fig:identity_ofiq} relates OFIQ acceptance (the percentage of images passing all 23 measures) at the 5\% discard thresholds to the identity similarity between original and documentized images. We measure it as the cosine similarity of CurricularFace~\cite{curricularface} rather than AdaFace embeddings, keeping evaluation independent of the identity loss. QIE, FIE, and FLUX.2 [klein] combine high acceptance with the lowest identity similarity on all datasets, indicating substantial identity drift. PuLID-FLUX and InfiniteYou obtain higher identity similarity but significantly lower acceptance. Both Face2Doc models attain high acceptance together with the highest identity similarity on all datasets, improving acceptance without sacrificing identity. On LFW-Test, Face2Doc-S3 raises acceptance over Face2Doc-S2 from 77.4\% to 81.7\%, at slightly lower identity similarity (0.763 versus 0.796), since its stronger corrections, such as clearing hair and removing makeup, also change appearance relative to the input.

Table~\ref{tab:frgc-verification} measures the impact of documentization on face verification. For each of the 568 FRGC identities, one randomly selected unconstrained image is documentized by every method. Each version, including the original, is compared with CurricularFace FRS against the remaining original images of the same identity (mated) and of the other identities (non-mated), giving 38{,}760 mated and 21{,}976{,}920 non-mated comparisons. We report the False Match Rate (FMR), the proportion of non-mated comparisons falsely declared matches, the corresponding False Non-Match Rate (FNMR) for mated comparisons, and the Equal Error Rate (EER), where FMR and FNMR are equal~\cite{iso19795_1}. Face2Doc-S3 increases the EER from 0.188\% to only 0.224\% and the FNMR at 0.01\% FMR from 0.193\% to 0.351\%, whereas the competing methods raise the latter to between 2.621\% (Qwen-Image-2.1) and 37.954\% (FIE). Face2Doc-S2 performs slightly better. At 0.01\% FMR, the FNMR rises by 0.09 and 0.16 percentage points for Face2Doc-S2 and Face2Doc-S3, respectively, corresponding to 35 and 61 additional false non-matches among 38{,}760 mated comparisons, compared with 941 for the best competing method.

\begin{table}[t]
\centering
\scriptsize
\setlength{\tabcolsep}{4pt}
\begin{tabular*}{\linewidth}{@{\extracolsep{\fill}}lccc@{}}
\toprule
\textbf{Method} & \textbf{EER (\%)~$\downarrow$}
& \textbf{\shortstack{FNMR (\%)~$\downarrow$\\at 0.1\% FMR}}
& \textbf{\shortstack{FNMR (\%)~$\downarrow$\\at 0.01\% FMR}} \\
\midrule
Original           & 0.188 &  0.191 &  0.193 \\
\midrule
QIE     & 1.233 &  5.446 & 15.266 \\
FIE & 3.465 & 19.943 & 37.954 \\
FLUX.2 [klein]      & 2.304 & 13.096 & 29.141 \\
Qwen-Image-2.1      & 0.328 &  0.730 &  2.621 \\
PuLID-FLUX          & 0.474 &  1.259 &  3.692 \\
InfiniteYou        & 0.756 &  1.618 &  4.995 \\
\midrule
Face2Doc-S2        & \textbf{0.209} & \textbf{0.219} & \textbf{0.284} \\
Face2Doc-S3        & 0.224 &  0.237 &  0.351 \\
\bottomrule
\end{tabular*}
\vspace{0mm}
\caption{Face verification on FRGC with CurricularFace. Documentized and original probes of 568 identities are compared against a gallery of the remaining original photos. Best documentized results are shown in bold.}
\label{tab:frgc-verification}
\end{table}

\subsection{Downstream Application: D-MAD}
We evaluate Face2Doc on the downstream application of D-MAD, where a suspected document image is compared with a live capture of the claimed subject to decide whether the document is a morph containing that identity. We use FEI Morph v3~\cite{di2023combining,pellegrini2025foundation}, built on the FEI database~\cite{fei} (200 subjects), containing 8{,}000 landmark-based and 3{,}999 generative morphs, produced by eight and four morphing algorithms, respectively. Three live captures per subject are used: clearly non-compliant head pose, smiling expression, and slightly darker illumination, the latter two being considered suitable live captures in prior D-MAD evaluations~\cite{acida,sfdemorpher}. The live captures belong to the contributor whose image hosts the spliced~\cite{MAD_survey} landmark-based morphs, a configuration deemed more challenging~\cite{acida}. We leave both inputs unchanged (\emph{Orig.}), apply Face2Doc to the live capture only (\emph{L}), or apply it to both images (\emph{B}).

\begin{figure}[htpb]
    \centering
    \includegraphics[width=\linewidth]{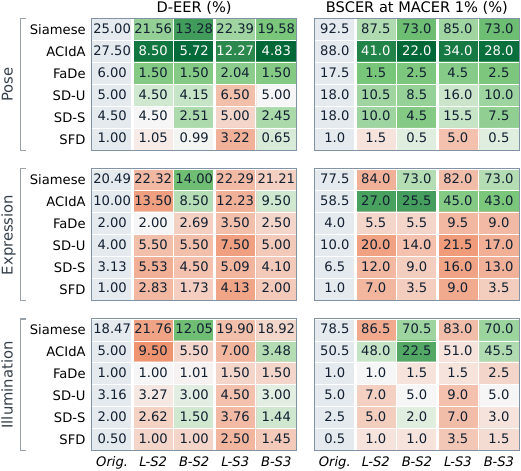}
    \caption{D-EER (left) and BSCER at MACER $=$ 1\% (right) in \% on FEI Morph v3 under pose, expression, and illumination variations in live images. \emph{Orig.} uses unmodified inputs, while \emph{L}/\emph{B} applies Face2Doc to live only/both document and live images, using Stage~2 (S2) or Stage~3 (S3). Green/red marks improvement/deterioration relative to \emph{Orig.} on a square-root color scale.}
    \label{fig:dmad-results}
\end{figure}

We evaluate six D-MAD methods from two families~\cite{MAD_survey}. The feature difference-based Siamese~\cite{siamese} and ACIdA~\cite{acida} compare features of both images. Face Demorphing (FaDe)~\cite{face_demorphing}, StyleDemorpher (SD-U and SD-S, trained on landmark-based~\cite{utw_morphs} and StyleGAN2~\cite{stylegan2} morphs, respectively)~\cite{styledemorpher}, and SFDemorpher (SFD)~\cite{sfdemorpher} are demorphing-based, using the live capture to reconstruct the other contributor. Following ISO/IEC~20059~\cite{iso20059}, the Morphing Attack Classification Error Rate (MACER) is the rate of morphed samples wrongly classified as bona fide, and the Bona fide Sample Classification Error Rate (BSCER) is the rate of bona fide samples wrongly classified as morphs. We report the Detection Equal Error Rate (\mbox{D-EER}), where MACER$=$BSCER, and BSCER at MACER $=$ 1\%, the lowest BSCER accepting at most 1\% of morphs. Figure~\ref{fig:dmad-results} reports results over all morphs.

Documentizing both images matches or outperforms documentizing only the live capture in D-EER in nearly all cases. Although FEI provides frontal neutral portraits as document images, only 3.0\% of them pass all 23 OFIQ measures at the 5\% thresholds, mostly failing on luminance and illumination. Thus, documentizing both maps the two images to the same domain. Face2Doc-S2 also often matches or outperforms Face2Doc-S3. Since the FEI live captures mainly vary in pose, expression, and illumination, which Stage~2 training already covers (Sec.~\ref{sec:stage2}), the in-the-wild corrections of Stage~3 offer little benefit on FEI. Instead, D-MAD benefits from the higher identity similarity (Fig.~\ref{fig:identity_ofiq}) and verification performance (Tab.~\ref{tab:frgc-verification}) of Stage~2, as it relies on identity cues. We therefore focus on \emph{B-S2} below.

Feature difference-based methods improve in BSCER under all three variations. For ACIdA, it drops from 88.0\%, 58.5\%, and 50.5\% to 22.0\%, 25.5\%, and 22.5\% for pose, smiles, and illumination, respectively. Demorphing-based methods benefit only under non-compliant pose, where the D-EER of FaDe drops from 6.00\% to 1.50\%. With smiles, their D-EER rises slightly, at most from 4.00\% to 5.50\% for SD-U. For illumination, the results vary only marginally.

Thus, the benefit of documentization depends on the downstream system and on the type and severity of non-compliance, and should be validated rather than assumed.

\subsection{Ablation Studies and Limitations}

\begin{table}[htpb]
\centering
\scriptsize
\begin{tabular*}{\linewidth}{@{\extracolsep{\fill}}lcc@{}}
\toprule
\textbf{Variant} & \textbf{OFIQ Acceptance\,(\%)\,$\uparrow$} & \textbf{ID Similarity\,$\uparrow$} \\
\midrule
Face2Doc-S2                              & 83.6 & 0.830 \\
\quad w/o $\ell_{\mathrm{ID}}$           & 84.9 & 0.635 \\
\quad $r=y$ for all pairs                & 78.2 & 0.728 \\
\midrule
Face2Doc-S3                              & 86.1 & 0.806 \\
\quad w/o data curation                  & 79.6 & 0.820 \\
\quad + CFD data pairs                   & 83.4 & 0.813 \\
\quad w/o $\ell_{\mathrm{ID}}$           & 86.5 & 0.796 \\
\quad $g_{\mathrm{S3}}(t)=1-t$                         & 85.7 & 0.808 \\
\quad $r=x$ for all pairs                & 74.2 & 0.866 \\
\bottomrule
\end{tabular*}
\vspace{0mm}
\caption{Face2Doc ablations averaged over the three evaluation datasets. $\ell_{\mathrm{ID}}$, $r$, and $g$ follow Eqs.~\eqref{eq:identity_loss} and~\eqref{eq:id_weight}. OFIQ acceptance uses the 5\% UC1 thresholds, and ID similarity is the mean CurricularFace cosine similarity to the input.}
\label{tab:ablation}
\end{table}

\par{\textbf{Stage~2 identity loss.}}
Table~\ref{tab:ablation} ablates two Stage~2 design choices, both of which stem from the training data. Since LivePortrait and FIE do not fully preserve identity, the targets of these pairs contain identity cues absent from the input, and the flow-matching loss alone drives the model to hallucinate them. Removing $\ell_{\mathrm{ID}}$ accordingly leaves OFIQ acceptance largely unchanged but reduces ID similarity from 0.830 to 0.635. Using the target as reference ($r=y$) for all pairs, as is common in prior work~\cite{refldm,LU2025111312,osdface}, reinforces this mismatch rather than correcting it and reduces both acceptance and ID similarity. Therefore, anchoring $\ell_{\mathrm{ID}}$ to the input ($r=x$) for these pairs is essential.

\par{\textbf{Stage~3 training data.}}
The curation pipeline of Sec.~\ref{sec:vlm_judge} is essential for Stage~3 to improve over Stage~2. Without it, Stage~3 is trained on all identity-gated Stage~2 outputs, which yields 2.1$\times$ more pairs but inherits the failures of Stage~2. As a result, OFIQ acceptance drops to 79.6\%, below Stage~2 itself. ID similarity rises slightly, but only because edits such as removing occluding hair or makeup are omitted. Mixing in the CFD pairs of Stage~2 at a 50\% sampling ratio also lowers acceptance to 83.4\%, as it halves the exposure to real-world inputs.

\par{\textbf{Stage~3 identity loss.}}
After curation, removing $\ell_{\mathrm{ID}}$ reduces ID similarity only slightly to 0.796 at comparable acceptance. Since the curated targets are identity-gated against the inputs, the flow-matching loss is now aligned with $\ell_{\mathrm{ID}}$, which therefore acts as a safeguard. With $g_{\mathrm{S3}}(t)=1-t$, both metrics remain close to Stage~3, but the high-noise estimates that shape global structure receive less weight, making global failures such as face occlusions persist more often. Our choice of $g_{\mathrm{S3}}(t)=t$ thus trades minor attributes such as expression for global ones. Finally, using the real input instead of the synthetic target as reference ($r=x$) raises ID similarity to 0.866 but reduces acceptance to 74.2\%, as face recognition embeddings entangle non-identity attributes~\cite{blendface} and $\ell_{\mathrm{ID}}$ then enforces copying expression and occluding hair from the input.

\begin{figure}[t]
\centering
\includegraphics[width=\linewidth]{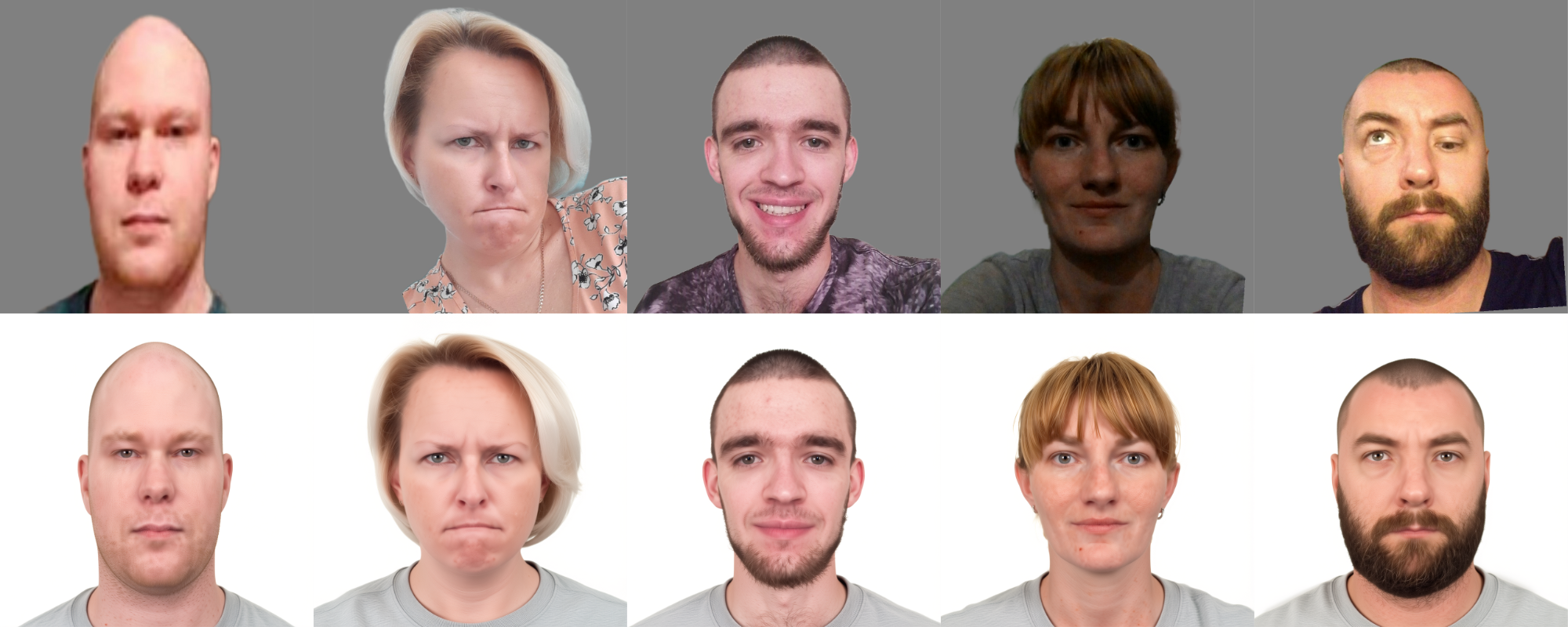}
\caption{Examples of limitations of Face2Doc-S3: preprocessed EasyPortrait inputs (top) and documentized outputs (bottom).}
\label{fig:limitations}
\end{figure}

\par{\textbf{Limitations.}} Figure~\ref{fig:limitations} shows representative limitations of Face2Doc. In the first example, a geometric distortion of the input image is transferred to the output, since such distortions are not part of the training corpus. The second shows a tense expression that is not fully neutralized. In the third example, an open-mouth smile is reduced to a closed-mouth smile rather than a neutral expression. This likely stems from target curation (Sec.~\ref{sec:vlm_judge}), which admitted such slight smiles because fully neutral targets were often hard to obtain. In the fourth example, hair that only partially covers the eyebrows is not always removed. In the last example, the model imposes symmetry on the face, altering the person's natural appearance. The same behavior extends to large head rotations, where the model must reconstruct the half of the face that is not visible and typically does so by mirroring features from the visible half.

\section{Conclusion}
We presented Face2Doc, a method that documentizes unconstrained portraits while preserving identity by constructing its own supervision from controlled portraits, synthetic degradations, and curated synthetic targets for real images. Whereas the evaluated baselines trade identity preservation against OFIQ acceptance, Face2Doc achieves both, and its outputs verify nearly as reliably as the originals. Documentization can also improve D-MAD, depending on the detector and the degree of non-compliance. Future work will study when documentization benefits a given downstream system and apply it to large in-the-wild datasets to train D-MAD methods.
\par{\noindent\textbf{Ethical considerations.}} Documentization could be misused on photographs collected without consent, and the outputs may contain hallucinated details. Such outputs are meant to support biometric systems, not replace genuine captures, and require human oversight in operational use.\par{\noindent\textbf{Acknowledgments.}}
This research was funded by the European Union under the Horizon Europe programme, Grant Agreement No. 101121280. Views and opinions expressed are however those of the author(s) only and do not necessarily reflect the views of the EU/Executive Agency. Neither the EU nor the granting authority can be held responsible for them.

{\small
\bibliographystyle{ieee}
\bibliography{egbib}

@article{chicago_db_1,
  author = {Ma, Debbie S. and Correll, Joshua and Wittenbrink, Bernd},
  title = {The {Chicago} {Face} {Database}: A Free Stimulus Set of Faces and Norming Data},
  journal = {Behavior Research Methods},
  year = {2015},
  volume = {47},
  number  = {4},
  pages = {1122--1135},
  doi = {10.3758/s13428-014-0532-5}
}

@article{chicago_db_2,
  author  = {Ma, Debbie S. and Kantner, Justin and Wittenbrink, Bernd},
  title   = {{Chicago} {Face} {Database}: Multiracial Expansion},
  journal = {Behavior Research Methods},
  year    = {2021},
  volume  = {53},
  number  = {3},
  pages   = {1289--1300},
  doi     = {10.3758/s13428-020-01482-5}
}

@article{chicago_db_3,
  author  = {Lakshmi, Anjana and Wittenbrink, Bernd and
             Correll, Joshua and Ma, Debbie S.},
  title   = {The {India} {Face} {Set}: International and Cultural Boundaries Impact Face Impressions and Perceptions of Category Membership},
  journal = {Frontiers in Psychology},
  volume  = {12},
  pages   = {627678},
  year    = {2021},
  doi     = {10.3389/fpsyg.2021.627678}
}

@article{acida,
  author  = {Di Domenico, Nicol{\`o} and Borghi, Guido and Franco, Annalisa and Maltoni, Davide},
  title   = {Improving Accomplice Detection in the Morphing Attack},
  journal = {Machine Intelligence Research},
  year    = {2025},
  volume  = {22},
  number  = {3},
  pages   = {484--498},
  doi     = {10.1007/s11633-024-1533-1},
}

@INPROCEEDINGS{fluxsynid,
  author={Ismayilov, Raul and Sero, Dzemila and Spreeuwers, Luuk},
  booktitle={IEEE/CVF International Conference on Computer Vision Workshops (ICCVW)}, 
  title={{FLUXSynID}: A Framework for Identity-Controlled Synthetic Face Generation with Document and Live Images}, 
  year={2025},
  pages={3757--3767},
  doi={10.1109/ICCVW69036.2025.00392}}

@article{styledemorpher,
  title={{StyleDemorpher}: High-Quality Face Demorphing via {StyleGAN2}'s Latent Space},
  author={Ismayilov, Raul and Spreeuwers, Luuk and Batskos, Ilias},
  journal={Machine Vision and Applications},
  volume={36},
  number={5},
  pages={113},
  year={2025},
  doi={10.1007/s00138-025-01735-3}
}

@ARTICLE{face_demorphing,
  author={Ferrara, Matteo and Franco, Annalisa and Maltoni, Davide},
  journal={IEEE Transactions on Information Forensics and Security}, 
  title={Face Demorphing}, 
  year={2018},
  volume={13},
  number={4},
  pages={1008--1017},
  doi={10.1109/TIFS.2017.2777340}}

@INPROCEEDINGS{magic_passport,
  author={Ferrara, Matteo and Franco, Annalisa and Maltoni, Davide},
  booktitle={IEEE International Joint Conference on Biometrics (IJCB)}, 
  title={The Magic Passport}, 
  year={2014},
  pages={1--7},
  doi={10.1109/BTAS.2014.6996240}}

@ARTICLE{MAD,
  author={Raja, Kiran and Ferrara, Matteo and Franco, Annalisa and Spreeuwers, Luuk and Batskos, Ilias and de Wit, Florens and Gomez-Barrero, Marta and Scherhag, Ulrich and Fischer, Daniel and Venkatesh, Sushma Krupa and Singh, Jag Mohan and Li, Guoqiang and Bergeron, Loïc and Isadskiy, Sergey and Ramachandra, Raghavendra and Rathgeb, Christian and Frings, Dinusha and Seidel, Uwe and Knopjes, Fons and Veldhuis, Raymond and Maltoni, Davide and Busch, Christoph},
  journal={IEEE Transactions on Information Forensics and Security}, 
  title={Morphing Attack Detection-Database, Evaluation Platform, and Benchmarking}, 
  year={2021},
  volume={16},
  pages={4336--4351},
  doi={10.1109/TIFS.2020.3035252}}

@manual{icao9303,
  title        = {Doc 9303: Machine Readable Travel Documents},
  organization = {International Civil Aviation Organization},
  edition      = {Eighth},
  year         = {2021}
}

@manual{iso20059,
  title        = {{ISO/IEC} 20059:2025 Information Technology --- Methodologies to Evaluate the Resistance of Biometric Systems to Morphing Attacks},
  organization = {International Organization for Standardization},
  year         = {2025}
}

@manual{iso39794_5,
  title        = {{ISO/IEC} 39794-5:2019 Information Technology --- Extensible Biometric Data Interchange Formats --- Part 5: Face Image Data},
  organization = {International Organization for Standardization},
  year         = {2019}
}

@manual{iso29794_5,
  title        = {{ISO/IEC} 29794-5:2025 Information Technology --- Biometric Sample Quality --- Part 5: Face Image Data},
  organization = {International Organization for Standardization},
  year         = {2025}
}

@article{sfdemorpher,
  title   = {{SFDemorpher}: Generalizable Face Demorphing for Operational Morphing Attack Detection},
  author  = {Ismayilov, Raul and Spreeuwers, Luuk},
  journal = {arXiv preprint arXiv:2603.28322},
  year    = {2026}
}

@inproceedings{onot,
  title     = {{ONOT}: A High-Quality {ICAO}-Compliant Synthetic Mugshot Dataset},
  author    = {Di Domenico, Nicol{\`o} and Borghi, Guido and Franco, Annalisa and Maltoni, Davide},
  booktitle = {IEEE International Conference on Automatic Face and Gesture Recognition (FG)},
  pages     = {1--10},
  year      = {2024},
  doi       = {10.1109/FG59268.2024.10581986}
}

@inproceedings{webface,
  title     = {{WebFace260M}: A Benchmark Unveiling the Power of Million-Scale Deep Face Recognition},
  author    = {Zhu, Zheng and Huang, Guan and Deng, Jiankang and Ye, Yun and Huang, Junjie and Chen, Xinze and Zhu, Jiagang and Yang, Tian and Lu, Jiwen and Du, Dalong and Zhou, Jie},
  booktitle = {IEEE/CVF Conference on Computer Vision and Pattern Recognition (CVPR)},
  pages     = {10492--10502},
  year      = {2021}
}

@inproceedings{celebahq,
  title     = {Progressive Growing of {GANs} for Improved Quality, Stability, and Variation},
  author    = {Karras, Tero and Aila, Timo and Laine, Samuli and Lehtinen, Jaakko},
  booktitle = {International Conference on Learning Representations (ICLR)},
  year      = {2018}
}

@inproceedings{easyportrait,
  title     = {{EasyPortrait}: Face Parsing and Portrait Segmentation Dataset},
  author    = {Kvanchiani, Karina and Petrova, Elizaveta and Efremyan, Karen and Sautin, Alexander and Kapitanov, Alexander},
  booktitle = {International Conference on Computer Vision Theory and Applications (VISAPP)},
  pages     = {327--338},
  publisher = {SciTePress},
  year      = {2025},
  doi       = {10.5220/0013135300003912}
}

@inproceedings{blendface,
  title     = {{BlendFace}: Re-designing Identity Encoders for Face-Swapping},
  author    = {Shiohara, Kaede and Yang, Xingchao and Taketomi, Takafumi},
  booktitle = {IEEE/CVF International Conference on Computer Vision (ICCV)},
  pages     = {7634--7644},
  year      = {2023},
  doi       = {10.1109/ICCV51070.2023.00702}
}

@inproceedings{vae,
  title     = {Auto-Encoding Variational {Bayes}},
  author    = {Kingma, Diederik P. and Welling, Max},
  booktitle = {International Conference on Learning Representations (ICLR)},
  year      = {2014}
}

@article{qwen25vl,
  title   = {{Qwen2.5-VL} Technical Report},
  author  = {Bai, Shuai and Chen, Keqin and Liu, Xuejing and Wang, Jialin and Ge, Wenbin and Song, Sibo and Dang, Kai and Wang, Peng and Wang, Shijie and Tang, Jun and others},
  journal = {arXiv preprint arXiv:2502.13923},
  year    = {2025}
}

@inproceedings{mmdit,
  title     = {Scaling Rectified Flow Transformers for High-Resolution Image Synthesis},
  author    = {Esser, Patrick and Kulal, Sumith and Blattmann, Andreas and Entezari, Rahim and M{\"u}ller, Jonas and Saini, Harry and Levi, Yam and Lorenz, Dominik and Sauer, Axel and Boesel, Frederic and Podell, Dustin and Dockhorn, Tim and English, Zion and Rombach, Robin},
  booktitle = {International Conference on Machine Learning (ICML)},
  series    = {Proceedings of Machine Learning Research},
  volume    = {235},
  pages     = {12606--12633},
  year      = {2024}
}

@INPROCEEDINGS{7298679,
  author = {Zhu, Xiangyu and Lei, Zhen and Yan, Junjie and Yi, Dong and Li, Stan Z.},
  booktitle={IEEE Conference on Computer Vision and Pattern Recognition (CVPR)}, 
  title={High-fidelity Pose and Expression Normalization for face recognition in the wild}, 
  year={2015},
  pages={787--796},
  doi={10.1109/CVPR.2015.7298679}}

@inproceedings{frontalization_3d,
 author = {Hassner, Tal and Harel, Shai and Paz, Eran and Enbar, Roee},
 title = {Effective Face Frontalization in Unconstrained Images},
 booktitle = {IEEE Conference on Computer Vision and Pattern Recognition (CVPR)},
 pages = {4295--4304},
 year = {2015},
 doi = {10.1109/CVPR.2015.7299058}
}

@INPROCEEDINGS{8237529,
  author={Huang, Rui and Zhang, Shu and Li, Tianyu and He, Ran},
  booktitle={IEEE International Conference on Computer Vision (ICCV)}, 
  title={Beyond Face Rotation: Global and Local Perception {GAN} for Photorealistic and Identity Preserving Frontal View Synthesis}, 
  year={2017},
  pages={2458--2467},
  doi={10.1109/ICCV.2017.267}}

@INPROCEEDINGS{10658343,
  author={Gu, Yuming and Xu, Hongyi and Xie, You and Song, Guoxian and Shi, Yichun and Chang, Di and Yang, Jing and Luo, Linjie},
  booktitle={IEEE/CVF Conference on Computer Vision and Pattern Recognition (CVPR)}, 
  title={{DiffPortrait3D}: Controllable Diffusion for Zero-Shot Portrait View Synthesis}, 
  year={2024},
  pages={10456--10465},
  doi={10.1109/CVPR52733.2024.00995}}

@INPROCEEDINGS{10376629,
  author={Ponglertnapakorn, Puntawat and Tritrong, Nontawat and Suwajanakorn, Supasorn},
  booktitle={IEEE/CVF International Conference on Computer Vision (ICCV)}, 
  title={{DiFaReli}: Diffusion Face Relighting}, 
  year={2023},
  pages={22589--22600},
  doi={10.1109/ICCV51070.2023.02070}}

@article{10.1145/3687903,
  author  = {Yoon, Jae Shin and Shu, Zhixin and Ren, Mengwei and Zhang, Cecilia and Hold-Geoffroy, Yannick and Singh, Krishna Kumar and Zhang, He},
  title   = {Generative Portrait Shadow Removal},
  journal = {ACM Transactions on Graphics},
  year    = {2024},
  volume  = {43},
  number  = {6},
  pages   = {201},
  doi     = {10.1145/3687903}
}

@inproceedings{9878847,
  author    = {Lyu, Junfeng and Wang, Zhibo and Xu, Feng},
  title     = {Portrait Eyeglasses and Shadow Removal by Leveraging {3D} Synthetic Data},
  booktitle = {IEEE/CVF Conference on Computer Vision and Pattern Recognition (CVPR)},
  year      = {2022},
  pages     = {3419--3429},
  doi       = {10.1109/CVPR52688.2022.00342}
}

@InProceedings{Li_2026_CVPR,
    author    = {Li, Jiahao and Yin, Shiqi and Lian, Zhenxiang and Guo, Jingtao},
    title     = {{Diff-SemiER}: Transparency-Aware Adaptive Fusion Diffusion Model with Generative Prior for Semi-Transparent Eyeglasses Removal},
    booktitle = {IEEE/CVF Conference on Computer Vision and Pattern Recognition (CVPR)},
    year      = {2026},
    pages     = {30813--30822}
}

@INPROCEEDINGS{11147751,
  author={Ruan, Bo-Kai and Shuai, Hong-Han},
  booktitle={IEEE/CVF Conference on Computer Vision and Pattern Recognition Workshops (CVPRW)}, 
  title={{MAD}: Makeup All-in-One with Cross-Domain Diffusion Model}, 
  year={2025},
  pages={740--749},
  doi={10.1109/CVPRW67362.2025.00079}}

@InProceedings{Gavas_2026_CVPR,
    author    = {Gavas, Ekta and Banerjee, Sudipta and Hegde, Chinmay and Memon, Nasir},
    title     = {{DiffClean}: Diffusion-based Makeup Removal for Accurate Age Estimation},
    booktitle = {IEEE/CVF Conference on Computer Vision and Pattern Recognition Workshops (CVPRW)},
    year      = {2026},
    pages     = {1516--1526}
}

@INPROCEEDINGS{9407808,
  author={Carver, William and Nwogu, Ifeoma},
  booktitle={IEEE Winter Conference on Applications of Computer Vision Workshops (WACVW)}, 
  title={Facial Expression Neutralization With {StoicNet}}, 
  year={2021},
  pages={201--208},
  doi={10.1109/WACVW52041.2021.00026}}

@INPROCEEDINGS{stylefnm,
  author={Cao, Hongliu and Do, Minh Nhat and Ravanel, Alexis and Thomas, Eoin},
  booktitle={International Joint Conference on Neural Networks (IJCNN)}, 
  title={Inclusive normalization of face images to passport format}, 
  year={2023},
  pages={1--9},
  doi={10.1109/IJCNN54540.2023.10191995}}

@INPROCEEDINGS{8099844,
  author={Cole, Forrester and Belanger, David and Krishnan, Dilip and Sarna, Aaron and Mosseri, Inbar and Freeman, William T.},
  booktitle={IEEE Conference on Computer Vision and Pattern Recognition (CVPR)}, 
  title={Synthesizing Normalized Faces from Facial Identity Features}, 
  year={2017},
  pages={3386--3395},
  doi={10.1109/CVPR.2017.361}}

@INPROCEEDINGS{8954431,
  author={Qian, Yichen and Deng, Weihong and Hu, Jiani},
  booktitle={IEEE/CVF Conference on Computer Vision and Pattern Recognition (CVPR)}, 
  title={Unsupervised Face Normalization With Extreme Pose and Expression in the Wild}, 
  year={2019},
  pages={9843--9850},
  doi={10.1109/CVPR.2019.01008}}

@misc{frll,
  title={{Face Research Lab London Set}},
  author={Lisa DeBruine and Benedict Jones},
  year={2017},
  howpublished = {\url{https://doi.org/10.6084/m9.figshare.5047666.v5}},
}

@techreport{ofiq,
  author      = {Merkle, Johannes and Rathgeb, Christian and Herdeanu, Bogdan and Tams, Benjamin and Lou, Dhay-Parn and D{\"o}rsch, Andr{\'e} and Schaubert, Maximilian and Dehen, Jannis and Chen, Lu and Yin, Xinwei and Huang, Dong and Stratmann, Anna and Ginzler, Matthias and Grimmer, Marcel and Busch, Christoph},
  title       = {{Open Source Face Image Quality} ({OFIQ}) -- Implementation and Evaluation of Algorithms},
  institution = {Federal Office for Information Security (BSI)},
  type        = {Project final report},
  year        = {2024},
  url         = {https://www.bsi.bund.de/dok/OFIQ1-e}
}

@article{LU2025111312,
title = {Visual style prompt learning using diffusion models for blind face restoration},
journal = {Pattern Recognition},
volume = {161},
pages = {111312},
year = {2025},
doi = {10.1016/j.patcog.2024.111312},
author = {Lu, Wanglong and Wang, Jikai and Wang, Tao and Zhang, Kaihao and Jiang, Xianta and Zhao, Hanli},
}

@article{qie,
  title   = {{Qwen-Image} Technical Report},
  author  = {Wu, Chenfei and Li, Jiahao and Zhou, Jingren and Lin, Junyang and Gao, Kaiyuan and Yan, Kun and Yin, Sheng-ming and Bai, Shuai and Xu, Xiao and Chen, Yilei and others},
  journal = {arXiv preprint arXiv:2508.02324},
  year    = {2025}
}

@inproceedings{pulid,
  author    = {Guo, Zinan and Wu, Yanze and Chen, Zhuowei and Chen, Lang and Zhang, Peng and He, Qian},
  title     = {{PuLID}: Pure and Lightning {ID} Customization via Contrastive Alignment},
  booktitle = {Advances in Neural Information Processing Systems (NeurIPS)},
  year      = {2024},
  volume    = {37},
  pages     = {36777--36804},
  doi       = {10.52202/079017-1159}
}

@INPROCEEDINGS{infiniteyou,
  author={Jiang, Liming and Yan, Qing and Jia, Yumin and Liu, Zichuan and Kang, Hao and Lu, Xin},
  booktitle={IEEE/CVF International Conference on Computer Vision (ICCV)}, 
  title={{InfiniteYou}: Flexible Photo Recrafting While Preserving Your Identity}, 
  year={2025},
  pages={10898--10907},
  doi={10.1109/ICCV51701.2025.01014}}

@inproceedings{arc2face,
  author    = {Paraperas Papantoniou, Foivos and Lattas, Alexandros and Moschoglou, Stylianos and Deng, Jiankang and Kainz, Bernhard and Zafeiriou, Stefanos},
  title     = {{Arc2Face}: A Foundation Model for {ID}-Consistent Human Faces},
  booktitle = {European Conference on Computer Vision (ECCV)},
  year      = {2024},
  pages     = {241--261},
  doi       = {10.1007/978-3-031-72913-3_14}
}

@inproceedings{codeformer,
  author    = {Zhou, Shangchen and Chan, Kelvin C. K. and Li, Chongyi and Loy, Chen Change},
  title     = {Towards Robust Blind Face Restoration with Codebook Lookup Transformer},
  booktitle = {Advances in Neural Information Processing Systems (NeurIPS)},
  year      = {2022},
  volume    = {35},
  pages     = {30599--30611},
  doi       = {10.52202/068431-2218}
}

@ARTICLE{icao_biolab,
  author={Ferrara, Matteo and Franco, Annalisa and Maio, Dario and Maltoni, Davide},
  journal={IEEE Transactions on Information Forensics and Security}, 
  title={Face Image Conformance to {ISO/ICAO} Standards in Machine Readable Travel Documents}, 
  year={2012},
  volume={7},
  number={4},
  pages={1204--1213},
  doi={10.1109/TIFS.2012.2198643}}

@INPROCEEDINGS{biogaze,
  author={Elatfi, Osama and Di Domenico, Nicol{\`o} and Borghi, Guido and Franco, Annalisa and Maltoni, Davide},
  booktitle={IEEE International Conference on Automatic Face and Gesture Recognition (FG)}, 
  title={{BioGaze}: a Framework for Evaluating the Photographic Requirements of the {ISO/IEC} 39794-5 Standard}, 
  year={2025},
  pages={1--10},
  doi={10.1109/FG61629.2025.11099423}}

@inproceedings{icao_curriculum,
  author    = {Mudgalgundurao, Raghavendra and Schuch, Patrick and Khurana, Aryan and Ramachandra, Raghavendra and Raja, Kiran},
  title     = {Generating {ICAO}-Compliant Synthetic Face Images via Curriculum-Guided Diffusion},
  booktitle = {International Conference on Pattern Recognition (ICPR)},
  year      = {2027},
  pages     = {47--63},
  doi       = {10.1007/978-3-032-31930-2_4}
}

@inproceedings{lora,
  author    = {Hu, Edward J. and Shen, Yelong and Wallis, Phillip and Allen-Zhu, Zeyuan and Li, Yuanzhi and Wang, Shean and Wang, Lu and Chen, Weizhu},
  title     = {{LoRA}: Low-Rank Adaptation of Large Language Models},
  booktitle = {International Conference on Learning Representations (ICLR)},
  year      = {2022}
}

@inproceedings{flow_matching,
  author    = {Lipman, Yaron and Chen, Ricky T. Q. and Ben-Hamu, Heli and Nickel, Maximilian and Le, Matt},
  title     = {Flow Matching for Generative Modeling},
  booktitle = {International Conference on Learning Representations (ICLR)},
  year      = {2023}
}

@inproceedings{rectified_flow,
  author    = {Liu, Xingchao and Gong, Chengyue and Liu, Qiang},
  title     = {Flow Straight and Fast: Learning to Generate and Transfer Data with Rectified Flow},
  booktitle = {International Conference on Learning Representations (ICLR)},
  year      = {2023}
}

@misc{AI_toolkit,
  author       = {{Ostris}},
  title        = {{AI Toolkit}},
  howpublished = {\url{https://github.com/ostris/ai-toolkit}},
  year         = {2023},
  note         = {Accessed: 2026-11-25}
}

@misc{pulid_github,
  author       = {{ToTheBeginning}},
  title        = {{PuLID} for {FLUX}},
  howpublished = {\url{https://github.com/ToTheBeginning/PuLID/blob/main/docs/pulid_for_flux.md}},
  year         = {2024},
  note         = {Accessed: 2026-11-25}
}

@article{fie,
  title   = {{FireRed-Image-Edit-1.0} Technical Report},
  author  = {{Super Intelligence Team} and Qiao, Changhao and Hui, Chao and Li, Chen and Wang, Cunzheng and Song, Dejia and Zhang, Jiale and Li, Jing and Xiang, Qiang and Wang, Runqi and others},
  journal = {arXiv preprint arXiv:2602.13344},
  year    = {2026}
}

@article{birefnet,
  author  = {Zheng, Peng and Gao, Dehong and Fan, Deng-Ping and Liu, Li and Laaksonen, Jorma and Ouyang, Wanli and Sebe, Nicu},
  title   = {Bilateral Reference for High-Resolution Dichotomous Image Segmentation},
  journal = {CAAI Artificial Intelligence Research},
  year    = {2024},
  volume  = {3},
  pages   = {9150038},
  doi     = {10.26599/AIR.2024.9150038}
}

@misc{flux2klein,
  author       = {{Black Forest Labs}},
  title        = {{FLUX.2 [klein]}: Towards Interactive Visual Intelligence},
  howpublished = {\url{https://bfl.ai/blog/flux2-klein-towards-interactive-visual-intelligence}},
  year         = {2026},
  note         = {Accessed: 2026-11-25}
}

@article{qwenimage21,
  title   = {{Qwen-Image-2.0} Technical Report},
  author  = {Zhao, Bing and Wu, Chenfei and Li, Deqing and Meng, Hao and Li, Jiahao and Zhang, Jie and Zhou, Jingren and Lin, Junyang and Gao, Kaiyuan and Cao, Kuan and others},
  journal = {arXiv preprint arXiv:2605.10730},
  year    = {2026}
}

@misc{lightning_lora,
  author       = {{LightX2V Contributors}},
  title        = {{Qwen-Image-Lightning}},
  howpublished = {\url{https://github.com/ModelTC/Qwen-Image-Lightning}},
  year         = {2025},
  note         = {Accessed: 2026-11-25}
}

@inproceedings{adamw,
  author    = {Loshchilov, Ilya and Hutter, Frank},
  title     = {Decoupled Weight Decay Regularization},
  booktitle = {International Conference on Learning Representations (ICLR)},
  year      = {2019}
}

@inproceedings{segface,
  author    = {Narayan, Kartik and VS, Vibashan and Patel, Vishal M.},
  title     = {{SegFace}: Face Segmentation of Long-Tail Classes},
  booktitle = {AAAI Conference on Artificial Intelligence (AAAI)},
  year      = {2025},
  volume    = {39},
  number    = {6},
  pages     = {6182--6190},
  doi       = {10.1609/aaai.v39i6.32661}
}

@misc{qwen38,
  author       = {{Qwen Team}},
  title        = {{Qwen3.8-Max}: A New Bar for Coding and Cowork},
  howpublished = {\url{https://qwen.ai/blog?id=qwen3.8}},
  year         = {2026},
  note         = {Accessed: 2026-12-03}

}

@inproceedings{refldm,
  author    = {Hsiao, Chi-Wei and Liu, Yu-Lun and Yang, Cheng-Kun and Kuo, Sheng-Po and Jou, Yucheun Kevin and Chen, Chia-Ping},
  title     = {{ReF-LDM}: A Latent Diffusion Model for Reference-Based Face Image Restoration},
  booktitle = {Advances in Neural Information Processing Systems (NeurIPS)},
  year      = {2024},
  volume    = {37},
  pages     = {74840--74867},
  doi       = {10.52202/079017-2380}
}

@article{liveportrait,
  title   = {{LivePortrait}: Efficient Portrait Animation with Stitching and Retargeting Control},
  author  = {Guo, Jianzhu and Zhang, Dingyun and Liu, Xiaoqiang and Zhong, Zhizhou and Zhang, Yuan and Wan, Pengfei and Zhang, Di},
  journal = {arXiv preprint arXiv:2407.03168},
  year    = {2024}
}

@inproceedings{imagenet_c,
  author    = {Hendrycks, Dan and Dietterich, Thomas},
  title     = {Benchmarking Neural Network Robustness to Common Corruptions and Perturbations},
  booktitle = {International Conference on Learning Representations (ICLR)},
  year      = {2019}
}

@manual{iso19795_1,
  title        = {{ISO/IEC} 19795-1:2021 Information Technology --- Biometric Performance Testing and Reporting --- Part 1: Principles and Framework},
  organization = {International Organization for Standardization},
  year         = {2021}
}

@inproceedings{di2023combining,
  author    = {Di Domenico, Nicol{\`o} and Borghi, Guido and Franco, Annalisa and Maltoni, Davide},
  title     = {Combining Identity Features and Artifact Analysis for Differential Morphing Attack Detection},
  booktitle = {International Conference on Image Analysis and Processing (ICIAP)},
  year      = {2023},
  pages     = {100--111},
  doi       = {10.1007/978-3-031-43148-7_9}
}

@inproceedings{pellegrini2025foundation,
  author    = {Pellegrini, Lorenzo and Pandolfini, Serafino and Di Domenico, Nicol{\`o} and Borghi, Guido and Franco, Annalisa and Ferrara, Matteo and Maltoni, Davide},
  title     = {Foundation Models across Time: Benchmarking Detection of Evolving Face Morphing Attacks},
  booktitle = {European Conference on Computer Vision Workshops (ECCVW)},
  year      = {2026},
}

@article{fei,
  author  = {Thomaz, Carlos Eduardo and Giraldi, Gilson Antonio},
  title   = {A New Ranking Method for Principal Components Analysis and Its Application to Face Image Analysis},
  journal = {Image and Vision Computing},
  year    = {2010},
  volume  = {28},
  number  = {6},
  pages   = {902--913},
  doi     = {10.1016/j.imavis.2009.11.005}
}

@article{siamese,
  author  = {Borghi, Guido and Pancisi, Emanuele and Ferrara, Matteo and Maltoni, Davide},
  title   = {A Double Siamese Framework for Differential Morphing Attack Detection},
  journal = {Sensors},
  year    = {2021},
  volume  = {21},
  number  = {10},
  pages   = {3466},
  doi     = {10.3390/s21103466}
}

@manual{iso25722_draft,
  title        = {{ISO/IEC} {AWI} {TR} 25722: Demographic Variability of Face Image Quality Measures},
  organization = {{ISO/IEC JTC 1/SC 37}},
  note         = {3rd Working Draft, Document N1859, ISO/IEC JTC 1/SC 37/WG 3, March 2026},
  year         = {2026}
}

@inproceedings{editedid,
  author    = {Dong, Yuran and Dai, Hang and Ye, Mang},
  title     = {Optimizing {ID} Consistency in Multimodal Large Models: Facial Restoration via Alignment, Entanglement, and Disentanglement},
  booktitle = {International Conference on Learning Representations (ICLR)},
  year      = {2026}
}

@ARTICLE{MAD_survey,
  author={Venkatesh, Sushma and Ramachandra, Raghavendra and Raja, Kiran and Busch, Christoph},
  journal={IEEE Transactions on Technology and Society}, 
  title={Face Morphing Attack Generation and Detection: A Comprehensive Survey}, 
  year={2021},
  volume={2},
  number={3},
  pages={128--145},
  doi={10.1109/TTS.2021.3066254}}

@INPROCEEDINGS{osdface,
  author={Wang, Jingkai and Gong, Jue and Zhang, Lin and Chen, Zheng and Liu, Xing and Gu, Hong and Liu, Yutong and Zhang, Yulun and Yang, Xiaokang},
  booktitle={IEEE/CVF Conference on Computer Vision and Pattern Recognition (CVPR)}, 
  title={{OSDFace}: One-Step Diffusion Model for Face Restoration}, 
  year={2025},
  pages={12626--12636},
  doi={10.1109/CVPR52734.2025.01178}}

@INPROCEEDINGS{stylegan2,
  author={Karras, Tero and Laine, Samuli and Aittala, Miika and Hellsten, Janne and Lehtinen, Jaakko and Aila, Timo},
  booktitle={IEEE/CVF Conference on Computer Vision and Pattern Recognition (CVPR)}, 
  title={Analyzing and Improving the Image Quality of {StyleGAN}}, 
  year={2020},
  pages={8107--8116},
  doi={10.1109/CVPR42600.2020.00813}}

@INPROCEEDINGS{utw_morphs,
  author={Batskos, Ilias and Spreeuwers, Luuk},
  booktitle={International Workshop on Biometrics and Forensics (IWBF)}, 
  title={Improving Fully Automated Landmark-based Face Morphing}, 
  year={2024},
  pages={1--6},
  doi={10.1109/IWBF62628.2024.10593985}}

@INPROCEEDINGS{10744430,
  author={Banerjee, Sudipta and Mullangi, Sai Pranaswi and Wagle, Shruti and Hegde, Chinmay and Memon, Nasir},
  booktitle={IEEE International Joint Conference on Biometrics (IJCB)}, 
  title={Mitigating the Impact of Attribute Editing on Face Recognition}, 
  year={2024},
  pages={1--10},
  doi={10.1109/IJCB62174.2024.10744430}}

@INPROCEEDINGS{online_dmad,
  author={Di Domenico, Nicol{\`o} and Franco, Annalisa and Borghi, Guido and Maltoni, Davide},
  booktitle={IEEE International Conference on Automatic Face and Gesture Recognition (FG)}, 
  title={Quality-driven Adaptive Morphing Attack Detection in Operational Scenarios via Online Learning}, 
  year={2026},
  pages={1--9},
  doi={10.1109/FG67764.2026.11556966}}

@ARTICLE{iso25722_draft_thresholds,
  author={Utcke, Sven and Kramp, Sophia and Engelhardt, Sebastian and Kabbani, Wassim H. and Rathgeb, Christian and Schlett, Torsten and Merkle, Johannes and Tams, Benjamin and Dehen, Jonas and Busch, Christoph},
  journal={IEEE Access}, 
  title={Demographic Variability of Face Image Quality Measures in Operational Data}, 
  year={2026},
  volume={14},
  pages={35154--35170},
  doi={10.1109/ACCESS.2026.3668017}}

@INPROCEEDINGS{curricularface,
  author={Huang, Yuge and Wang, Yuhan and Tai, Ying and Liu, Xiaoming and Shen, Pengcheng and Li, Shaoxin and Li, Jilin and Huang, Feiyue},
  booktitle={IEEE/CVF Conference on Computer Vision and Pattern Recognition (CVPR)}, 
  title={{CurricularFace}: Adaptive Curriculum Learning Loss for Deep Face Recognition}, 
  year={2020},
  pages={5900--5909},
  doi={10.1109/CVPR42600.2020.00594}}

@INPROCEEDINGS{adaface,
  author={Kim, Minchul and Jain, Anil K. and Liu, Xiaoming},
  booktitle={IEEE/CVF Conference on Computer Vision and Pattern Recognition (CVPR)}, 
  title={{AdaFace}: Quality Adaptive Margin for Face Recognition}, 
  year={2022},
  pages={18729--18738},
  doi={10.1109/CVPR52688.2022.01819}}

@INPROCEEDINGS{frgc,
  author={Phillips, P. J. and Flynn, P. J. and Scruggs, T. and Bowyer, K. W. and Jin Chang and Hoffman, K. and Marques, J. and Jaesik Min and Worek, W.},
  booktitle={IEEE Computer Society Conference on Computer Vision and Pattern Recognition (CVPR)}, 
  title={Overview of the face recognition grand challenge}, 
  year={2005},
  volume={1},
  pages={947--954},
  doi={10.1109/CVPR.2005.268}}

@ARTICLE{mtcnn,
  author={Zhang, Kaipeng and Zhang, Zhanpeng and Li, Zhifeng and Qiao, Yu},
  journal={IEEE Signal Processing Letters}, 
  title={Joint Face Detection and Alignment Using Multitask Cascaded Convolutional Networks}, 
  year={2016},
  volume={23},
  number={10},
  pages={1499--1503},
  doi={10.1109/LSP.2016.2603342}}

@INPROCEEDINGS{dcface,
  author={Kim, Minchul and Liu, Feng and Jain, Anil and Liu, Xiaoming},
  booktitle={IEEE/CVF Conference on Computer Vision and Pattern Recognition (CVPR)}, 
  title={{DCFace}: Synthetic Face Generation with Dual Condition Diffusion Model}, 
  year={2023},
  pages={12715--12725},
  doi={10.1109/CVPR52729.2023.01223}}

@INPROCEEDINGS{sface,
  author={Boutros, Fadi and Huber, Marco and Siebke, Patrick and Rieber, Tim and Damer, Naser},
  booktitle={IEEE International Joint Conference on Biometrics (IJCB)}, 
  title={{SFace}: Privacy-friendly and Accurate Face Recognition using Synthetic Data}, 
  year={2022},
  pages={1--11},
  doi={10.1109/IJCB54206.2022.10007961}}

@inproceedings{lfw,
  author    = {Huang, Gary B. and Mattar, Marwan and Berg, Tamara and Learned-Miller, Erik},
  title     = {Labeled Faces in the Wild: A Database for Studying Face Recognition in Unconstrained Environments},
  booktitle = {Workshop on Faces in `Real-Life' Images: Detection, Alignment, and Recognition},
  year      = {2008}
}

@misc{ofiq_repo,
  author       = {{BSI-OFIQ Contributors}},
  title        = {{OFIQ: Open Source Face Image Quality}},
  howpublished = {\url{https://github.com/BSI-OFIQ/OFIQ-Project}},
  year         = {2026},
  note         = {Version 1.1.2. Accessed: 2026-11-25}
}

@INPROCEEDINGS{fan,
author={Bulat, Adrian and Tzimiropoulos, Georgios},
booktitle={IEEE International Conference on Computer Vision (ICCV)},
title={How Far Are We from Solving the {2D} \& {3D} Face Alignment Problem? (and a Dataset of 230,000 {3D} Facial Landmarks)},
year={2017},
pages={1021--1030},
doi={10.1109/ICCV.2017.116}}

@ARTICLE{flame,
author={Li, Tianye and Bolkart, Timo and Black, Michael J. and Li, Hao and Romero, Javier},
journal={ACM Transactions on Graphics},
title={Learning a Model of Facial Shape and Expression from {4D} Scans},
year={2017},
volume={36},
number={6},
pages={194:1--194:17},
doi={10.1145/3130800.3130813}}

@ARTICLE{deca,
author={Feng, Yao and Feng, Haiwen and Black, Michael J. and Bolkart, Timo},
journal={ACM Transactions on Graphics},
title={Learning an Animatable Detailed {3D} Face Model from In-the-Wild Images},
year={2021},
volume={40},
number={4},
pages={88:1--88:13},
doi={10.1145/3450626.3459936}}

@ARTICLE{cfg,
title={Classifier-Free Diffusion Guidance},
author={Ho, Jonathan and Salimans, Tim},
journal={arXiv preprint arXiv:2207.12598},
year={2022}}

@misc{cache_dit,
author       = {{Cache-DiT Contributors}},
title        = {{Cache-DiT: A PyTorch-native Inference Engine with Cache, Parallelism, Quantization and CPU Offload for DiTs}},
howpublished = {\url{https://github.com/vipshop/cache-dit}},
year         = {2025},
note         = {Version 1.5.0. Accessed: 2026-11-25}
}

@inproceedings{vllm,
  author = {Kwon, Woosuk and Li, Zhuohan and Zhuang, Siyuan and Sheng, Ying and Zheng, Lianmin and Yu, Cody Hao and Gonzalez, Joseph E. and Zhang, Hao and Stoica, Ion},
  title = {Efficient Memory Management for Large Language Model Serving with {PagedAttention}},
  booktitle = {Proceedings of the 29th Symposium on Operating Systems Principles},
  pages = {611--626},
  year = {2023},
  doi = {10.1145/3600006.3613165}
}
}

\clearpage
\appendix
\setcounter{figure}{0}
\setcounter{table}{0}
\renewcommand{\thefigure}{S\arabic{figure}}
\renewcommand{\thetable}{S\arabic{table}}
\section*{Supplementary Material}

This supplementary material provides additional implementation details (Sec.~\ref{sec:impl}), details of the Stage~2 degradations and the Stage~3 target curation (Sec.~\ref{sec:data}), and additional results (Sec.~\ref{sec:results}). We use the method names and abbreviations introduced in the main paper.

\section{Implementation Details} \label{sec:impl}

\subsection{Training Hyperparameters}

Table~\ref{tab:hyperparameters} lists the training settings of all three stages. All stages train rank-32 LoRA~\cite{lora} adapters on all linear layers of the transformer blocks of the frozen Qwen-Image-Edit-2511 (QIE)~\cite{qie} MMDiT~\cite{mmdit} at $1024 \times 1024$ resolution in bfloat16 precision, using AdamW~\cite{adamw} with a weight decay of $10^{-4}$, gradient checkpointing, and the weighted timestep sampling of AI Toolkit~\cite{AI_toolkit}. We maintain an Exponential Moving Average (EMA) of the LoRA weights, updated after every optimizer step with the decay in Tab.~\ref{tab:hyperparameters}, and use the EMA weights as the final adapters.

\begin{table}[htpb]
\centering
\scriptsize
\begin{tabularx}{\linewidth}{@{}Xccc@{}}
\toprule
 & Stage 1 & Stage 2 & Stage 3 \\
\midrule
Initialization & -- & Stage 1 & Stage 1 \\
Training steps & 5,000 & 3,250 & 8,000 \\
Batch size & 4 & $1 \times 4^{*}$ & $1 \times 4^{*}$ \\
Learning rate & $10^{-4}$ & $10^{-4}$ & $3 \cdot 10^{-5}$ \\
EMA decay & 0.99 & 0.96 & 0.99 \\
Horizontal flips & yes & no & no \\
$\eta_k$ & -- & 0.15 & 0.05 \\
$g_k(t)$ & -- & $1 - t$ & $t$ \\
Identity loss ramp & -- & steps 250--1,250 & steps 250--1,250 \\
\bottomrule
\end{tabularx}
\vspace{0mm}
\caption{Training hyperparameters. The identity loss is zero before the ramp, increases linearly over it, and is disabled for $t \geq 0.9$. $^{*}$Batch size 1 with 4 gradient accumulation steps.}
\label{tab:hyperparameters}
\end{table}

\subsection{Inference and Target Construction Settings}
At inference, both Face2Doc stages use the distilled Lightning LoRA~\cite{lightning_lora} with four denoising steps and the Face2Doc LoRA at scale 1.0, without Classifier-Free Guidance (CFG)~\cite{cfg} (i.e., CFG scale 1.0). The Lightning LoRA is applied at full strength for Stage~2 and at half strength for Stage~3 to reduce visible artifacts. By contrast, the Stage~3 target construction uses eight denoising steps for finer facial details, with the Lightning LoRA at full strength.

\subsection{Head Alignment}
All input images are aligned to a common head placement before documentization. We detect facial landmarks with FAN~\cite{fan} and level the eyes. We then fit the FLAME head model~\cite{flame} with the DECA encoder~\cite{deca} and render the fitted head with a neutral expression and pose, so that the measured head size and position are not affected by expression or head rotation. The image is scaled and translated so that this head is horizontally centered and matches the median vertical position and size of the heads in the Chicago Face Database (CFD)~\cite{chicago_db_1, chicago_db_2, chicago_db_3} training portraits at $1024 \times 1024$ resolution. If the FLAME fit is unreliable, the alignment falls back to the FAN landmarks. Finally, BiRefNet~\cite{birefnet} replaces the background with uniform gray.

\subsection{Competing Methods}
All competing methods receive the same aligned inputs as Face2Doc and generate at $1024 \times 1024$ resolution in bfloat16 precision. For all methods, we use the settings recommended by the respective authors. The image editing models QIE, FireRed-Image-Edit (FIE)~\cite{fie}, Qwen-Image-2.1~\cite{qwenimage21}, and FLUX.2 [klein]~\cite{flux2klein} edit the input with the Stage~3 restoration prompt. The identity-conditioned generators PuLID-FLUX~\cite{pulid,pulid_github} and InfiniteYou~\cite{infiniteyou} generate a new portrait from a descriptive version of this prompt, using the input image as identity reference. Both prompts are listed in Sec.~\ref{sec:prompts}.

\subsection{Prompts} \label{sec:prompts}
Figure~\ref{fig:prompts} lists all restoration prompts used in this work. The Face2Doc prompts begin with the trigger token \texttt{s7ll2f4h}, adopted from FLUXSynID~\cite{fluxsynid}, a rare token that the model learns to associate with the document-style appearance. Both Face2Doc stages use the Stage~3 prompt at inference.

\begin{figure}[htpb]
\begin{promptbox}{Stage 1 (training)}
\texttt{s7ll2f4h}, A high-quality frontal portrait of a person with the face centered, looking directly at the camera, eyes fully open, mouth closed, with the lips fully sealed, and a neutral expression. The photo captures the person from the neck up, wearing a grey top slightly visible around the neck. White background.
\end{promptbox}
\begin{promptbox}{Stage 2 (training and initial restorations for Stage 3 targets)}
\texttt{s7ll2f4h}, Restore the input image into a high-quality frontal portrait of the person with the face centered, looking directly at the camera, eyes fully open, mouth closed, with the lips fully sealed, and a neutral expression. Capture the person from the neck up, wearing a grey top. Use a white background and remove any occlusions or accessories from the face and head such as hats or eyeglasses.
\end{promptbox}
\begin{promptbox}{Stage 3 (training and inference; QIE, FIE, Qwen-Image-2.1, and FLUX.2 [klein] receive it without \texttt{s7ll2f4h})}
\texttt{s7ll2f4h}, Restore the input image into a high-quality frontal portrait of the person with the face centered, looking directly at the camera, eyes fully open, mouth closed, with the lips fully sealed, and a neutral expression. Render a shine-free natural skin tone under neutral white lighting with no color casts. Hair must not cover the face, eyes or eyebrows. Remove all makeup. Capture the person from the neck up, wearing a grey top. Use a white background and remove any occlusions or accessories from the face and head such as hats or eyeglasses.
\end{promptbox}
\begin{promptbox}{Descriptive prompt (PuLID-FLUX and InfiniteYou)}
A high-quality frontal portrait of a person with the face centered, looking directly at the camera, eyes fully open, mouth closed, with the lips fully sealed, and a neutral expression. Shine-free natural skin tone under neutral white lighting with no color casts. Hair does not cover the face, eyes or eyebrows. No makeup. The photo captures the person from the neck up, wearing a grey top slightly visible around the neck. White background. No occlusions or accessories on the face and head such as hats or eyeglasses.
\end{promptbox}
\caption{Prompts used for training, Stage 3 target construction, and inference.}
\label{fig:prompts}
\end{figure}

\section{Training Data} \label{sec:data}

\subsection{Stage 2 Degradations}
\begin{figure*}[t]
\centering
\includegraphics[width=0.98\textwidth]{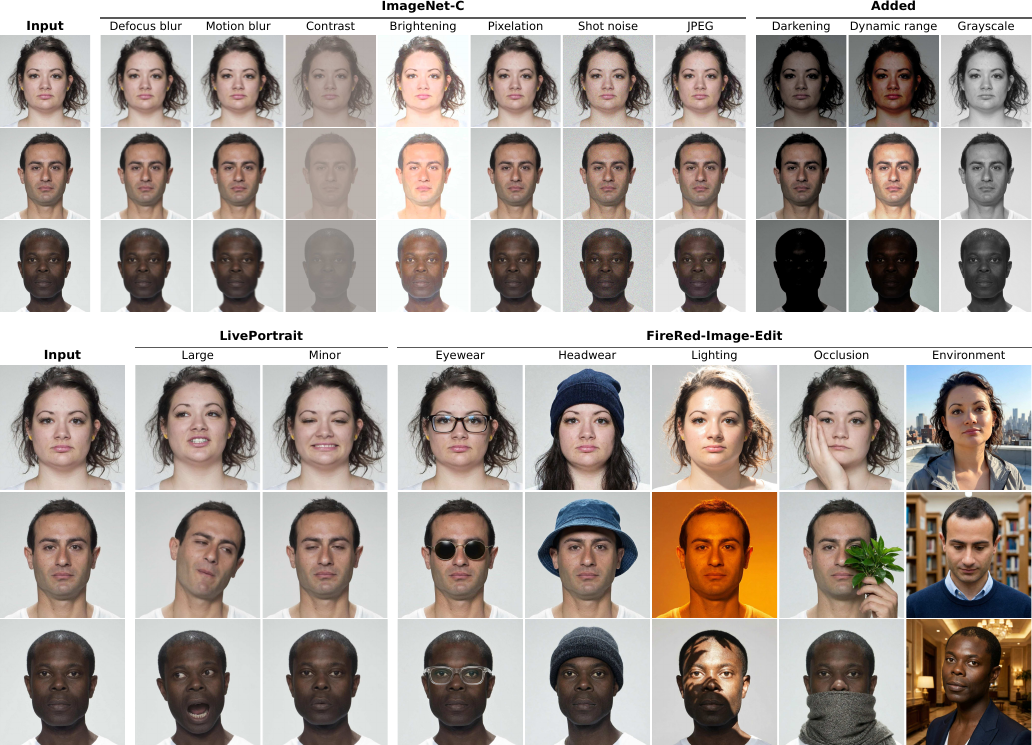}
\caption{Examples of the 17 Stage~2 degradations. Each row shows an input portrait followed by its degradations: seven adapted from ImageNet-C~\cite{imagenet_c}, three added ones, two LivePortrait~\cite{liveportrait} edits with large and minor changes, and five FIE~\cite{fie} edits with a different variation per person. Due to license restrictions, portraits from FRLL~\cite{frll} are shown in place of the CFD images.}
\label{fig:stage2_examples}
\end{figure*}

Each CFD target is paired with 17 synthetic inputs, shown in Fig.~\ref{fig:stage2_examples}. Ten are traditional image degradations. Seven of them are adapted from ImageNet-C~\cite{imagenet_c}: defocus blur, motion blur, reduced contrast, brightening, pixelation, shot noise, and JPEG compression. For each image, its severity is drawn uniformly from three consecutive ImageNet-C levels, 2--4 for motion blur, brightening, shot noise, and JPEG compression, 3--5 for defocus blur and pixelation, and 1--3 for reduced contrast, so that each degradation is clearly visible but remains realistic. We add three degradations that are common in uncontrolled captures: darkening, which mirrors brightening with the same levels, dynamic range changes, which apply a random gamma correction followed by a random monotonic tone curve at one of three strength levels, and grayscale conversion.

Two variations use LivePortrait~\cite{liveportrait}, which edits the head pose, gaze, and expression of a portrait through its facial keypoints. For large changes, all controls, such as head rotation, gaze, eye openness, and mouth shape, are set to random values. For minor changes, only one or two of eye closure, mouth shape, and smile are slightly adjusted, imitating small inconsistencies in otherwise compliant captures. Edits are resampled until their AdaFace~\cite{adaface} cosine similarity to the input is at least 0.85.

The remaining five variations use FIE~\cite{fie} with fixed prompt templates, each filled with a variation drawn at random per image. All templates and variations are part of our code release. \emph{Eyewear} adds clear eyeglasses or, in 20\% of the cases, sunglasses. \emph{Headwear} adds one of six types of headwear, such as a baseball cap or a raised hood, keeping the eyes and face visible. \emph{Lighting} applies one of 21 conditions, such as low light, backlight, glare, or color casts. \emph{Occlusion} adds a partial occlusion by a scarf over the chin, mouth, or nose, a face mask, a hand, a plant, or a held object such as a phone, book, or cup. \emph{Environment} re-renders the portrait as a new neck-up photograph in one of 45 scenes, such as a gym, library, or city street, with matching clothing, head pose, expression, and lighting. 

All FIE edits use 40 denoising steps with a CFG scale of 4.0 and a negative prompt against identity changes, reframing, and image artifacts, accelerated with the DBCache method of Cache-DiT~\cite{cache_dit}. An edit is accepted when its AdaFace cosine similarity to the input reaches a threshold between 0.60 and 0.75, depending on how strongly the variation changes the face. Otherwise, it is regenerated with a new seed. After every five failed attempts, the threshold for that image is relaxed by 10\%, and the most similar candidate so far is kept. Environment edits must additionally keep the face size and position close to the input and may not contain a prominent second face.

\subsection{Stage 3 Target Curation}

\subsubsection{SegFace Checks}
SegFace~\cite{segface} segments each restoration into facial regions. Hair is checked within the face region enclosed by the FAN~\cite{fan} landmarks of the lower jaw and the eyebrows. We divide this region by a line connecting both sides of the jaw contour below the eyes into an upper part with the eyebrows and eyes and a lower part with the mouth and chin. The check fails if hair in the upper part covers at least 1\% of the face region, or if hair in the lower part covers at least 5\% of the face region. A visible inner mouth, glasses, and headwear are flagged whenever SegFace detects them. Each finding adds a fixed repair command to the edit prompt: ``Push the hair back so the face is fully visible.'' for hair, ``Close the lips fully.'' for a visible inner mouth, ``Remove the glasses.'' for glasses, and ``Remove the hat.'' for headwear.

\subsubsection{VLM Specialists}
The three specialists use Qwen3.8-27B~\cite{qwen38} in FP8 precision, served with vLLM~\cite{vllm}, with thinking enabled, a reasoning budget of 8,192 tokens, a temperature of 0.3, a top-$p$ of 0.95, and a top-$k$ of 20. Each specialist has its own system prompt with a role description, judging principles, a rubric of its assigned criteria, and a fixed vocabulary of repair commands per criterion, such as ``Remove the eye makeup.'' or ``Make both eyes look directly into the camera.'' Among others, the judging principles instruct the model to mark a criterion as failed only for clear defects, to assess every criterion independently, and not to flag or request the removal of intrinsic identity features such as moles, scars, freckles, or wrinkles. The system prompt is followed by calibration examples, each consisting of a user turn with a documentized CelebA-HQ~\cite{celebahq} image and an assistant turn with its reference answer. Every specialist has three examples that pass all its criteria and three or four that fail at least one, covering its most frequent failures. Due to license restrictions, the calibration images are not shown. The answer for the candidate restoration is constrained to a JSON schema with a pass or fail decision, evidence, and a repair command for each assigned criterion. For the edit prompt, the SegFace commands and the commands of all failed VLM criteria are concatenated and prefixed with the trigger token \texttt{s7ll2f4h}. The full prompts and calibration labels are part of our code release.

\subsubsection{Human Inspection}
Of the 20,071 Stage~2 restorations that pass the initial identity gate, 35.8\% pass all automatic SegFace and VLM checks and 64.2\% are flagged for a targeted second edit. These edits have a large impact on the final dataset, with 45.6\% of the accepted targets coming from an edited restoration. Table~\ref{tab:curation} relates the failed checks to the human decisions. Due to the large number of decisions and the frequent failure of several checks at once, the inspector did not record reasons for rejection. Therefore, the table shows how the decisions are distributed for each failed check rather than which check caused them. The most frequent failures are makeup (42.2\% of the restorations) and hair over the upper face (21.8\%), reflecting the nature of the celebrity images in CelebA-HQ. Glasses, headwear, and occlusions are rarely detected, as Stage~2 is explicitly trained to remove them. Rejection becomes more likely with the number of failed checks, rising from 54.1\% for one to 79.9\% for three or more. Even of the restorations that pass all checks, 38.6\% were rejected, confirming the need for human inspection. Finally, accepted edited targets have a lower mean AdaFace similarity than their initial restorations (0.818 versus 0.880), reflecting the larger changes allowed in the second editing pass.

\begin{table}[htpb]
\centering
\scriptsize
\setlength{\tabcolsep}{3.5pt}
\begin{tabularx}{\linewidth}{@{}Xrrrr@{}}
\toprule
 & & \multicolumn{3}{c}{\textbf{Human Decision (\%)}} \\
\cmidrule(l){3-5}
\textbf{Failed Check} & \textbf{Failures (\%)} & \textbf{Accept Initial} & \textbf{Accept Edit} & \textbf{Reject} \\
\midrule
\multicolumn{5}{@{}l}{\emph{SegFace}} \vspace{0.5mm}\\
Hair over upper face & 21.8 & 0.3 & 26.5 & 73.2 \\
Hair over lower face & 0.2 & 0.0 & 13.6 & 86.4 \\
Visible inner mouth & 5.7 & 0.6 & 14.7 & 84.7 \\
Glasses & $<$0.1 & 0.0 & 100.0 & 0.0 \\
Headwear & 0.2 & 0.0 & 40.4 & 59.6 \\
\midrule
\multicolumn{5}{@{}l}{\emph{Gaze and expression VLM specialist}} \vspace{0.5mm}\\
Gaze & 2.1 & 14.3 & 24.2 & 61.5 \\
Eye openness & 0.4 & 5.6 & 46.5 & 47.9 \\
Expression & 3.4 & 19.9 & 33.4 & 46.7 \\
\midrule
\multicolumn{5}{@{}l}{\emph{Makeup and appearance VLM specialist}} \vspace{0.5mm}\\
Makeup & 42.2 & 0.4 & 33.2 & 66.4 \\
Skin color and illumination & 6.4 & 12.5 & 50.0 & 37.6 \\
Overall color & $<$0.1 & 0.0 & 70.0 & 30.0 \\
Facial shine & 7.5 & 15.2 & 29.7 & 55.1 \\
\midrule
\multicolumn{5}{@{}l}{\emph{Artifacts and scene VLM specialist}} \vspace{0.5mm}\\
Occlusion & $<$0.1 & 0.0 & 0.0 & 100.0 \\
Rendering artifacts & 3.0 & 26.1 & 28.9 & 45.0 \\
Background & 1.8 & 3.3 & 18.2 & 78.5 \\
Other image defects & 0.1 & 16.7 & 8.3 & 75.0 \\
\bottomrule
\end{tabularx}
\vspace{0mm}
\caption{Human decisions on the 20,071 restorations that pass the initial identity gate, grouped by the SegFace and VLM checks they fail. For each check, we report the share of failing restorations, together with how often the inspector accepted the initial restoration, accepted the edited restoration, or rejected both. Note that a restoration failing several checks appears in multiple rows.}
\label{tab:curation}
\end{table}

\section{Additional Results} \label{sec:results}
\subsection{Additional Qualitative Examples}

\begin{figure*}[htpb]
\centering
\includegraphics[width=\textwidth]{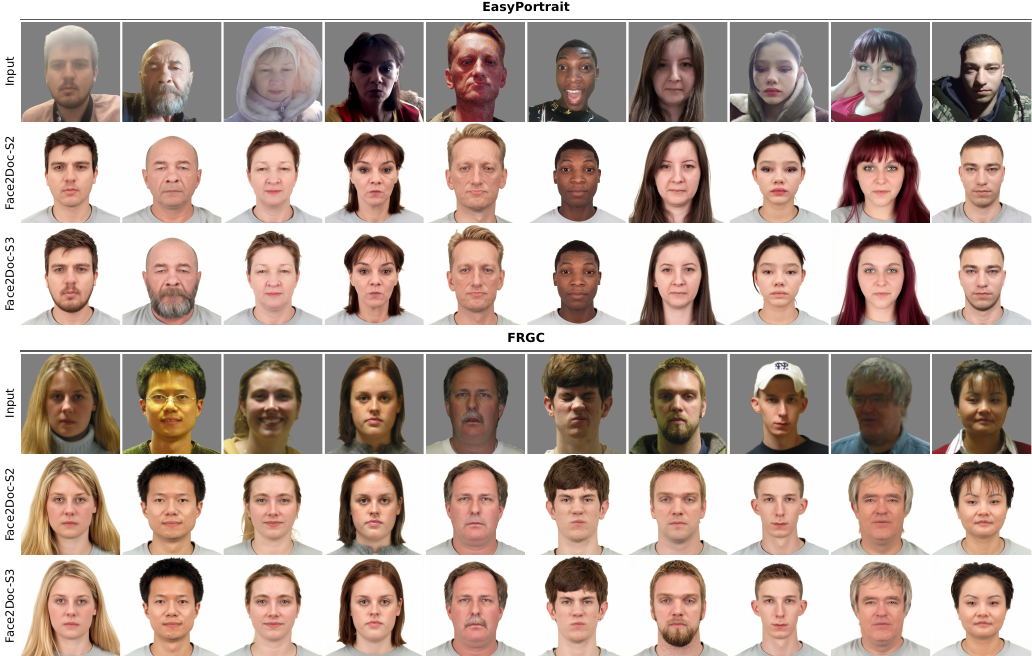}
\caption{Additional qualitative examples of Face2Doc-S2 and Face2Doc-S3 on EasyPortrait~\cite{easyportrait} and FRGC~\cite{frgc} images.}
\label{fig:qualitative_examples}
\end{figure*}

Figure~\ref{fig:qualitative_examples} shows additional restorations of Face2Doc-S2 and Face2Doc-S3 on EasyPortrait~\cite{easyportrait}, extended with examples from FRGC~\cite{frgc}. Face2Doc-S3 handles documentization better than Face2Doc-S2, removing excessive makeup and hair covering the face while preserving facial hair.

\begin{figure*}[htpb]
\centering
\includegraphics[width=\textwidth]{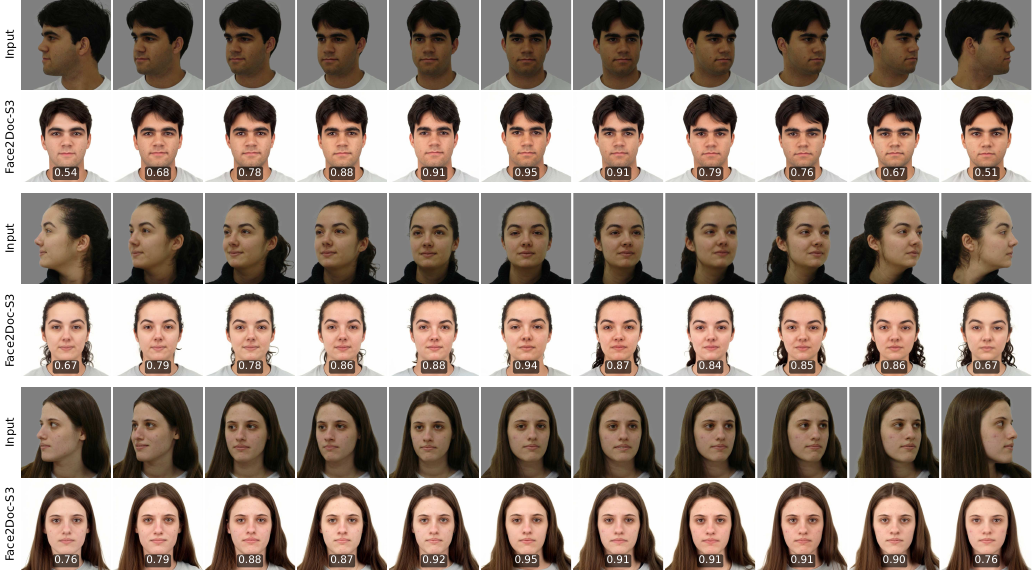}
\caption{Face2Doc-S3 restorations of three FEI~\cite{fei} identities across head poses, from left to right profile with the frontal image in the middle. Each restoration shows its CurricularFace~\cite{curricularface} cosine similarity to the original frontal image of the identity.}
\label{fig:fei_poses}
\end{figure*}

Figure~\ref{fig:fei_poses} shows Face2Doc-S3 restorations of FEI~\cite{fei} images of three identities, with head poses ranging from left to right profile. Since the images of an identity differ mainly in pose, we compare each restoration with the original frontal image of the identity. As the head turns away from the camera, less of the face is visible and the identity similarity of documentized images decreases, from 0.94--0.95 for the frontal images to 0.51--0.76 for the left and right profile views. Nevertheless, the restorations still resemble the person even for profile inputs. The profile inputs also reveal a limitation of documentization. Since the hidden side of the face must be inferred, asymmetric details visible on one side, such as skin blemishes and birthmarks, are transferred to the other side, producing a more symmetric face than the original.

\subsection{Results at Different OFIQ Discard Rates}
\begin{figure*}[htbp]
\centering
\includegraphics[width=0.97\linewidth]{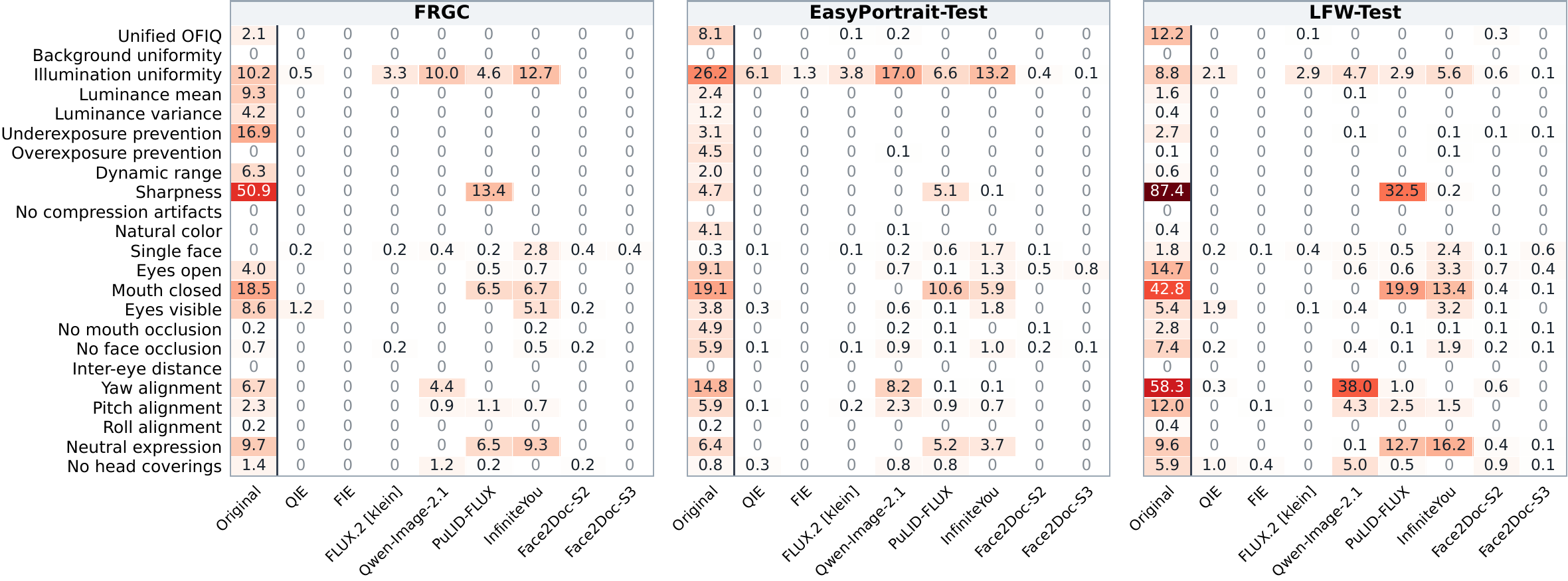}
\caption{OFIQ discard rates (\%) across three datasets at the 1\% UC1 thresholds of draft ISO/IEC TR 25722. Lighter cells indicate fewer discards. Colors are power-scaled with exponent 0.75.}
\label{fig:ofiq_components_1}
\end{figure*}

\begin{figure*}[htbp]
\centering
\includegraphics[width=0.97\linewidth]{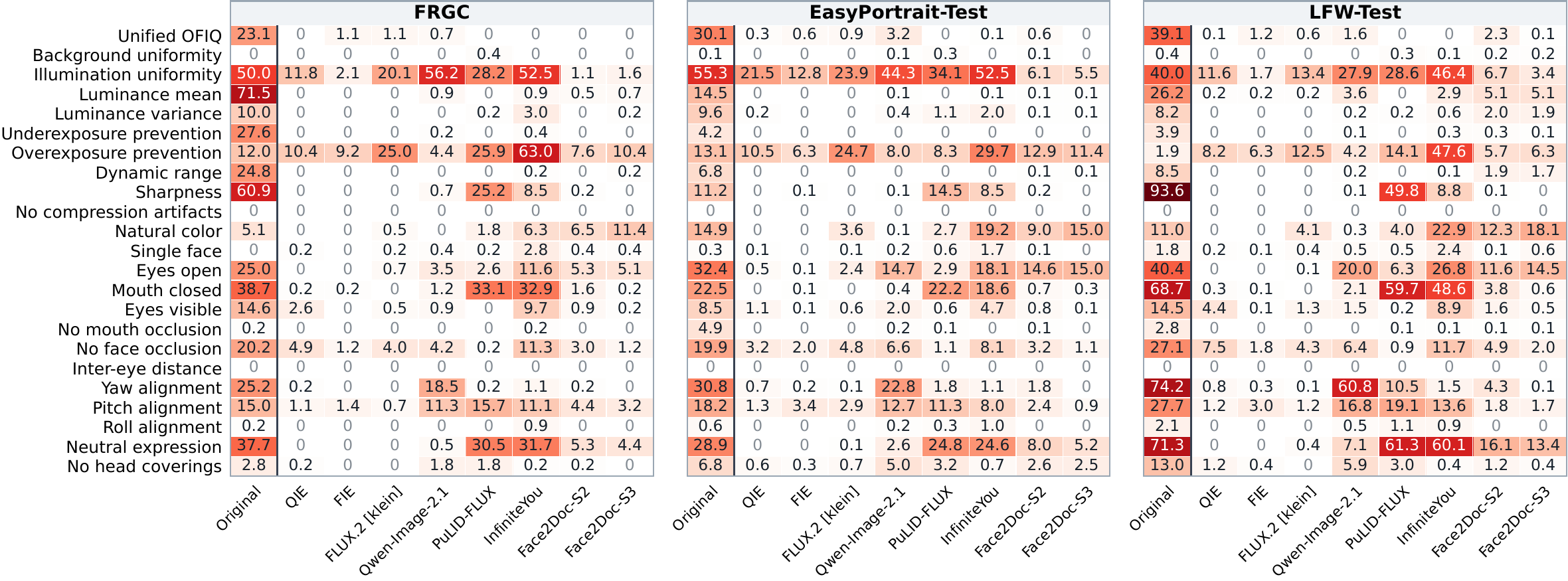}
\caption{OFIQ discard rates (\%) across three datasets at the 10\% UC1 thresholds of draft ISO/IEC TR 25722. Lighter cells indicate fewer discards. Colors are power-scaled with exponent 0.75.}
\label{fig:ofiq_components_10}
\end{figure*}

\begin{figure}[htpb]
\centering
\includegraphics[width=\linewidth]{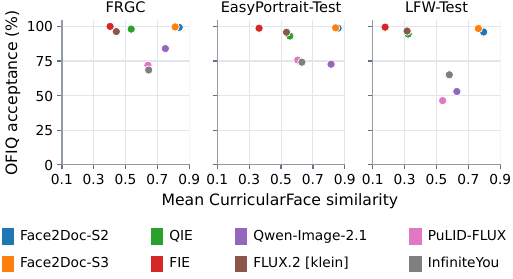}
\caption{Identity similarity versus OFIQ acceptance (percentage passing all 23 measures) at the 1\% UC1 thresholds. Methods closer to the top-right corner produce more compliant portraits while better preserving identity.}
\label{fig:identity_ofiq_1}
\end{figure}

\begin{figure}[htpb]
\centering
\includegraphics[width=\linewidth]{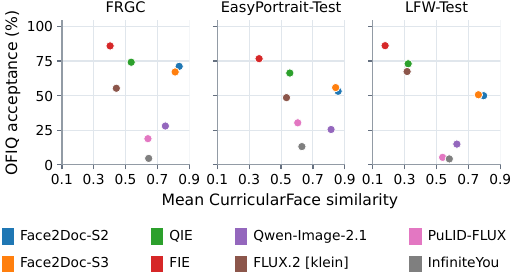}
\caption{Identity similarity versus OFIQ acceptance (percentage passing all 23 measures) at the 10\% UC1 thresholds. Methods closer to the top-right corner produce more compliant portraits while better preserving identity.}
\label{fig:identity_ofiq_10}
\end{figure}

The main paper evaluates OFIQ~\cite{ofiq, ofiq_repo} compliance at the UC1 thresholds that discard 5\% of operational images per measure, as specified in draft ISO/IEC TR 25722~\cite{iso25722_draft, iso25722_draft_thresholds}. Figures~\ref{fig:ofiq_components_1} and~\ref{fig:ofiq_components_10} report the discard rates at the more lenient 1\% and the stricter 10\% thresholds, and Figs.~\ref{fig:identity_ofiq_1} and~\ref{fig:identity_ofiq_10} relate the corresponding OFIQ acceptance to identity similarity. The identity similarities do not depend on the thresholds and match those of the main paper.

At the 1\% thresholds, both Face2Doc models discard at most 0.9\% of the images on any measure and pass all 23 measures for 96.0--99.6\% of the images, on par with QIE, FIE, and FLUX.2 [klein], while preserving identity far better. At the 10\% thresholds, acceptance drops for all methods, and Face2Doc reaches 49.9--71.1\%, below QIE (66.3--74.1\%) and FIE (76.7--86.1\%). Most Face2Doc discards stem from the natural color, eyes open, overexposure prevention, and, on LFW-Test, neutral expression measures, indicating where further improvements are possible. However, QIE and FIE retain far lower identity similarity on all datasets (0.18--0.55 versus 0.76--0.86 for Face2Doc), so their higher acceptance again comes at the cost of substantial identity drift. Since the 10\% thresholds discard a tenth of compliant operational images per measure by design, part of these discards may also be false rejections by OFIQ.

\subsection{Inference Time and Memory}
Table~\ref{tab:runtime} compares the inference time and peak GPU memory of all evaluated methods on a single NVIDIA RTX PRO 6000 GPU in bfloat16 precision. Times are averaged over ten $1024 \times 1024$ images after two warm-up images. Standard deviations are below 0.1\,s for all methods. Since Face2Doc builds on QIE, it needs only two additional LoRA adapters (Face2Doc and Lightning), which brings the peak GPU memory from 58.0 to 59.3\,GiB. The Lightning LoRA cuts the denoising steps from 40 to 4 and removes the need for CFG, shortening the inference time per image from 50.9\,s to 3.4\,s.

\begin{table}[htpb]
\centering
\scriptsize
\begin{tabular*}{\linewidth}{@{\extracolsep{\fill}}lrr@{}}
\toprule
\textbf{Method} & \textbf{Time (s)} & \textbf{Memory (GiB)} \\
\midrule
QIE & 50.9 & 58.0 \\
FIE & 49.4 & 58.0 \\
FLUX.2 [klein] & 2.5 & 34.8 \\
Qwen-Image-2.1 & 10.8 & 38.9 \\
PuLID-FLUX & 8.1 & 37.0 \\
InfiniteYou & 11.6 & 39.7 \\
\midrule
Face2Doc-S2 & 3.4 & 59.3 \\
Face2Doc-S3 & 3.4 & 59.3 \\
\bottomrule
\end{tabular*}
\vspace{0mm}
\caption{Inference time and peak GPU memory per $1024 \times 1024$ image on an NVIDIA RTX PRO 6000 GPU.}
\label{tab:runtime}
\end{table}

\end{document}